\documentclass[]{servicenow}

\usepackage[utf8]{inputenc}
\usepackage{amsmath}
\usepackage{booktabs}
\usepackage{multirow}
\usepackage{xcolor}
\usepackage{array}
\usepackage{colortbl}
\usepackage{trimclip}
\usepackage{wrapfig}
\usepackage{marvosym}
\makeatletter\def\NAT@nmfmt#1{\mbox{#1}}\def\NAT@aysep{,\nobreak}\makeatother
\usepackage{enumitem}
\setlist[itemize,enumerate]{leftmargin=*}
\graphicspath{{figures/}}

\newcommand{\poly}{Polyphonic Agents}
\newcommand{\mono}{Monophonic Agent}
\newcommand{\stave}{Agent Stave}
\newcommand{\luna}{\texttt{gpt-6-luna}}
\newcommand{\sol}{\texttt{gpt-6.1-sol}}

\definecolor{ourrow}{HTML}{E7F2EF}
\definecolor{note}{HTML}{5B6472}
\newlength{\mw}\newlength{\sdw}\newlength{\nw}
\newcommand{\cellwidths}[2]{\settowidth{\mw}{\textbf{#1}}\settowidth{\sdw}{\,$\pm$\,#2}\setlength{\nw}{0pt}}
\newcommand{\mn}[1]{\makebox[\mw][r]{#1}}
\newcommand{\sdn}[2]{\makebox[\sdw][l]{\,$\pm$\,#1}}
\newcommand{\ms}[3]{\mn{#1}\sdn{#2}{#3}}
\newcommand{\bms}[3]{\mn{\textbf{#1}}\sdn{#2}{#3}}
\newcommand{\ums}[3]{\mn{\underline{#1}}\sdn{#2}{#3}}

\newcommand{\wide}[1]{\makebox[\dimexpr\mw+\sdw+\nw\relax][c]{#1}}

\newcommand{\gloss}[1]{{\color{note}#1}}
\newcolumntype{L}[1]{>{\raggedright\arraybackslash}p{#1}}
\newsavebox{\fullbox}
\newcommand{\fulltab}[3]{\setlength{\tabcolsep}{0pt}\sbox{\fullbox}{\begin{tabular}{@{}#2@{}}#3\end{tabular}}%
  \setlength{\tabcolsep}{\dimexpr(\linewidth-\wd\fullbox)/\numexpr2*#1-2\relax\relax}%
  \fulltabstep{#1}{#2}{#3}\fulltabstep{#1}{#2}{#3}\fulltabstep{#1}{#2}{#3}%
  \clipbox{0pt}{\begin{tabular}{@{}#2@{}}#3\end{tabular}}}
\newcommand{\fulltabstep}[3]{\sbox{\fullbox}{\begin{tabular}{@{}#2@{}}#3\end{tabular}}%
  \addtolength{\tabcolsep}{\dimexpr(\linewidth-\wd\fullbox)/\numexpr2*#1-2\relax\relax}}
\newcommand{\shadedtable}{\setlength{\aboverulesep}{0pt}\setlength{\belowrulesep}{0pt}}
\newcommand{\tstrut}{\rule{0pt}{2.6ex}}
\newcommand{\bstrut}{\rule[-1.2ex]{0pt}{0pt}}
\newcommand{\ours}{\rowcolor{ourrow}}
\newcommand{\narrowfigwidth}{\ifdim\columnwidth<\textwidth \columnwidth\else 0.52\textwidth\fi}
\newlength{\tabw}
\newlength{\rowfigh}
\newcommand{\settabw}{\setlength{\tabw}{\ifdim\columnwidth<\textwidth \columnwidth\else 0.78\textwidth\fi}}

\definecolor{stagegreen}{HTML}{488D8A}
\definecolor{stagegreenbg}{HTML}{E4F0EF}
\tcbset{
  enhanced,
  colback=white!200!black,
  colframe=stagegreenbg,
  colbacktitle=stagegreenbg,
  title filled,
  coltitle=stagegreen,
  fonttitle=\bfseries,
  arc=3mm,
  outer arc=3mm,
  boxrule=0.5mm,
  toprule=0.5mm,
  bottomrule=0.5mm,
  titlerule=0.5mm,
  drop fuzzy shadow,
}
\hypersetup{
  colorlinks,
  linkcolor=stagegreen,
  citecolor=stagegreen,
  urlcolor=stagegreen
}
\hypersetup{pdftitle={Polyphonic Agents: Scaling Multi-Agent Automated Discovery with Directive Divergence and Selective Convergence}, pdfauthor={Yihong Tang, Guilong Li, Chunwei Yang, Fengjie Liang, Junlin He, Weipeng Deng, Dingyi Zhuang, Ao Qu, Zihan Wang, Chuanyang Jin, Tong Nie, Bang Liu, Lijun Sun, Issam H. Laradji, Spandana Gella}}
\DeclareRobustCommand{\titlelinkicon}[1]{\makebox[1.2em][c]{\raisebox{-0.1em}{#1}}\hspace{0.4em}}
\renewcommand{\snowdataformat}[2][]{{\small\ifstrempty{#1}{}{\titlelinkicon{#1}}#2}}

\renewcommand{\github}[1]{\snowdata[\textcolor{black}{\faGithub}]{#1}}

\title{{\linespread{1}\fontsize{15}{19}\selectfont Polyphonic Agents: Scaling Multi-Agent Automated Discovery\\with Directive Divergence and Selective Convergence\par}}

\newcommand{\eqmark}{\mbox{\scriptsize\Cancer}}
\newcommand{\cormark}[1]{\mbox{\scriptsize\ifstrempty{#1}{\textcolor{stagegreen}{\faEnvelopeSquare}}{\href{mailto:#1}{\textcolor{stagegreen}{\faEnvelopeSquare}}}}}
\renewcommand\authorformat[2][]{\mbox{\sffamily\bfseries #2$^{#1}$}}
\renewcommand\affiliationformat[2][]{\mbox{\normalsize $^{#1}$#2}}
\renewcommand\author[2][]{\addtolist[#1]{#2}{\authorlist}{\authorformat}{,\hspace{0.16em}}}
\author[1,2,3,\eqmark,\cormark{yihong.tang@mail.mcgill.ca}]{Yihong Tang}
\author[4,\eqmark]{Guilong Li}
\author[5,\eqmark]{Chunwei Yang}
\author[4,\eqmark]{Fengjie Liang}
\author[4,\eqmark]{Junlin He}
\author[6]{Ao Qu}
\author[7]{Weipeng Deng}
\author[6]{Dingyi Zhuang}
\author[1,2,3]{Zihan Wang}
\author[8]{Chuanyang Jin}
\author[2,9]{Haolun Wu}
\author[4]{Tong Nie}
\author[1]{Sicong Jiang}
\author[1]{Yu Tang}
\author[2,10,\cormark{bang.liu@umontreal.ca}]{Bang Liu}
\author[1,\cormark{lijun.sun@mcgill.ca}]{Lijun Sun}
\author[3,11,\cormark{issam.laradji@servicenow.com}]{Issam H. Laradji}
\author[1,2,3,\cormark{spandana.gella@servicenow.com}]{Spandana Gella}

\affiliation[1]{McGill University}
\affiliation[2]{Mila -- Quebec AI Institute}
\affiliation[3]{ServiceNow AI Research}
\affiliation[4]{The Hong Kong Polytechnic University}
\affiliation[5]{City University of Hong Kong}
\affiliation[6]{Massachusetts Institute of Technology}
\affiliation[7]{The University of Hong Kong}
\affiliation[8]{Johns Hopkins University}
\affiliation[9]{Stanford University}
\affiliation[10]{Universit\'e de Montr\'eal}
\affiliation[11]{University of British Columbia}

\snowdata{$^{\eqmark}$Equal contribution\hspace{1.5em}$^{\cormark{}}$Corresponding authors}
\github{\href{https://github.com/ServiceNow/Polyphonic-Agents}{github.com/ServiceNow/Polyphonic-Agents}}

\abstract{
Many LLM agent frameworks for automated discovery have emerged recently. They usually bundle single-agent search and multi-agent orchestration designs into one system. Which component drives their gains remains underexplored. To study this, we build \emph{\stave{}}, an extensible and composable infrastructure that fairly evaluates these methods. It faithfully ingests task environments, single-agent search, and multi-agent orchestration methods from their source code, and then composes these designs and evaluates them under identical settings. We find that existing multi-agent methods do not consistently outperform their single-agent counterparts. Agents sharing progress without maintaining distinct search directions tend to converge early, while pruning agents by score can discard promising solutions that these agents are still developing. We propose \emph{\poly{}}, where a hierarchy of orchestrators coordinates parallel agent tracks in separate workspaces. Each track has its own orchestrator and searches in isolation along an assigned direction (\emph{directive divergence}). At scheduled migrations, each track's orchestrator decides whether to ignore, combine, or adopt candidates from other tracks (\emph{selective convergence}). \poly{} achieve 906 cycles on Anthropic's kernel task and 99.1\% density on polyomino packing, the best reported results to date, and outperform existing methods on eight diverse FrontierCS and FrontierOR tasks. Our analysis shows that agents combine strengths from migrated candidates while following their assigned directions, and a small-budget run can further indicate whether a task benefits from additional agent tracks. These insights provide practical value for real-world automated discovery within constrained budgets.
}

\begin{document}
\edef\savedtopnumber{\arabic{topnumber}}\edef\savedtotalnumber{\arabic{totalnumber}}\edef\savedbottomnumber{\arabic{bottomnumber}}
\setcounter{topnumber}{1}\setcounter{totalnumber}{1}\setcounter{bottomnumber}{0}

\maketitle

\begin{center}
\includegraphics[width=\textwidth]{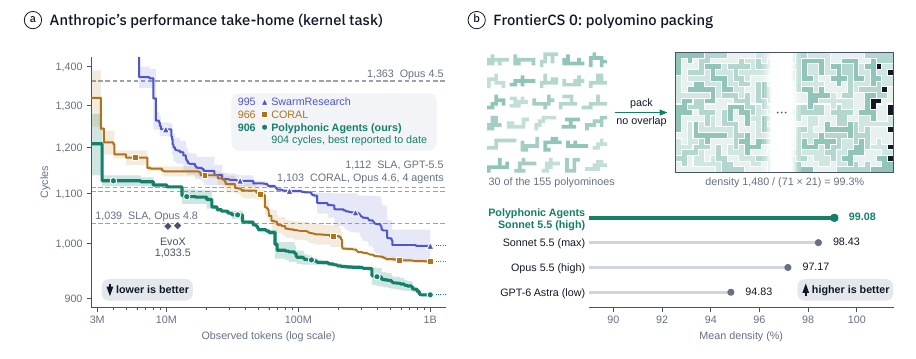}
\captionof{figure}{\poly{} set the best reported results on two challenges. (a)~Anthropic's kernel task (Codex, \sol{}): 906 cycles. (b)~Polyomino packing (Claude Code, Claude Sonnet~5.5): polyominoes are packed without overlap into the smallest rectangle, reaching 99.1\% mean density on the official instances.}
\label{fig:teaser}
\end{center}
\clearpage

\section{Introduction}
\label{sec:introduction}

LLM-driven automated discovery has recently drawn wide attention. These methods usually build on iterative search~\citep{funsearch,alphaevolve,aide,mlestar}, where an LLM agent proposes a \emph{candidate} solution, scores it with an evaluator, and uses that feedback to propose a better one. Frameworks for automated discovery operate at two levels: single-agent search and multi-agent orchestration. Some improve how a single agent searches and acts~\citep{shinkaevolve,evox,clianything}. Others coordinate multiple agents through a shared workspace, a central orchestrator, or parallel branches~\citep{coral,swarmresearch,ttc,forkflush,forgetting}. Most frameworks bundle changes at both levels and use different models and budgets~\citep{comparedbytokens}. When a system improves a result, it remains unclear whether the gain comes from single-agent search, multi-agent orchestration, or extra computation.

To study this question, we build \emph{\stave{}}, an extensible and composable infrastructure. It separates discovery frameworks into three layers: task environments, single-agent search, and multi-agent orchestration. \stave{} describes each search method by three modules: Context, Proposal, and Loop. This abstraction captures what information an agent sees, how it generates candidates, and how it updates state across iterations. Fair comparison relies on preserving the original behavior of each method. To this end, a coding agent wraps the source code of each method in a command line interface~\citep{clianything} and describes the method by these layers and modules. \stave{} therefore ingests methods faithfully, and ingested methods perform on par with their original implementations~(Section~\ref{sec:stave}). Modules can then be composed across methods under a unified architecture.

Using \stave{}, we find two patterns under a constrained token budget. For single-agent search, simple designs that get more evaluations match or outperform complex search designs on most tasks we study~(Section~\ref{sec:single}). Across tasks, higher scores are positively associated with more evaluation signals. For multi-agent orchestration, existing methods do not consistently outperform their single-agent counterparts~(Section~\ref{sec:existing}). 
When agents share a workspace~\citep{coral} or follow a central orchestrator~\citep{swarmresearch}, they are drawn to the leading direction and tend to converge early. When systems select across parallel agents solely by score~\citep{forkflush,forgetting}, they can discard promising developing solutions from other agents.
Island models~\citep{funsearch,shinkaevolve} transfer and replace candidates by mechanical rules, which can overwrite what each population is developing.

Given these challenges, we propose \emph{\poly{}}, a multi-agent orchestration method for automated discovery. A hierarchy of \emph{orchestrators} coordinates parallel agent tracks in isolated workspaces. Each agent track has an orchestrator and runs \mono{}, a lightweight search method with simplified designs for all modules~(Section~\ref{sec:single}). \poly{} introduce two mechanisms. Under \emph{directive divergence}, orchestrators assign each agent track a distinct \emph{direction} at the start. A direction states a core solution strategy in natural language. Each agent track searches in isolation along its direction throughout the run. 
Under \emph{selective convergence}, agent tracks periodically share their best candidates, and each track's orchestrator decides whether to ignore, combine, or adopt candidates from other tracks based on its direction, combining strengths while keeping each track on its own direction.

\poly{} reach a mean of 906 cycles on Anthropic's kernel task and 99.1\% mean density on polyomino packing~(Figure~\ref{fig:teaser}). Both are the best reported results to date. Under the same model and token budget, \poly{} also outperform all existing methods on eight diverse FrontierCS~\citep{frontiercs} and FrontierOR~\citep{frontieror} tasks. To summarize, our contributions are:
\begin{itemize}
\item We build \stave{}, an extensible and composable infrastructure that faithfully ingests task environments and methods from source code for controlled evaluation. We find that simple designs that obtain more evaluation signals match or outperform complex search designs on most tasks under a constrained budget, and existing multi-agent methods do not consistently outperform their single-agent counterparts.
\item We propose \poly{}, a multi-agent orchestration method for automated discovery with LLM agents. Through directive divergence and selective convergence, parallel agent tracks search in isolation along assigned directions and selectively ignore, combine, or adopt migrant candidates.
\item We show that assigned directions lead agent tracks to distinct approaches and that agent tracks combine strengths from migrated candidates while following their directions. A small-budget run can also indicate whether a task benefits from more agent tracks, which helps decide how many agent tracks to run within a constrained budget.
\end{itemize}

\section{Related Work}
\label{sec:related}

\textbf{LLM agents for automated discovery.}
Existing methods operate at two levels: single-agent search and multi-agent orchestration. Single-agent search methods explore candidates in different ways. Some evolve programs or heuristics across populations~\citep{funsearch,alphaevolve,shinkaevolve,eoh,reevo}, or evolve the search strategy itself~\citep{evox}. Others search over trees of candidates or hypotheses~\citep{aide,sela,arbor}, iteratively refine a single candidate~\citep{mlestar}, or merge candidates in a graph~\citep{tgrevodag}. General multi-agent frameworks assign agents distinct roles in a fixed workflow~\citep{camel,metagpt}. Multi-agent orchestration methods differ in how agents share progress. Agents share one workspace in CORAL~\citep{coral} and pool experience in GEA~\citep{gea}. A central agent selects parents or assigns experiments in Stateless Language Agents~\citep{sla} and SwarmResearch~\citep{swarmresearch}. SwarmResearch also reports that agents in a shared workspace converge on one approach. Fork-and-Flush~\citep{forkflush} continues from the best branch and discards the others. A team restarts from its best candidate in~\mbox{\citet{forgetting}}. In~\citet{ttc}, each agent claims a distinct approach in a shared directory and adopts a peer's approach after a better result. Their analysis models herding onto a few approaches.

\textbf{Infrastructure for automated discovery with LLM agents.}
Platforms such as SkyDiscover~\citep{skydiscover}, RSIHub~\citep{rsihub}, and FlashRSI~\citep{flashrsi} integrate multiple methods for automated discovery into a single codebase. However, they either reimplement each method with custom code or call its source code as a black box. Reimplementation can alter original behavior, while calling a black box prevents composing components across methods. They also bound runs by iterations, generations, or custom units, making comparisons across methods uneven. Recent studies highlight the need for fairer evaluation protocols, such as running unmodified upstream code and counting tokens for every agent role~\citep{sla}, or comparing methods under equal token budgets~\citep{comparedbytokens}. Following these protocols, \stave{} runs the source code of each method and enforces a shared budget across all agents. Each search method is described by three modules that can be composed across methods. \stave{} is also extensible, so users can ingest new task environments and methods and verify them against their original implementations.

\textbf{Diversity and migration in population-based search.}
Population-based search balances sharing candidates against keeping searches diverse. Evolutionary island models replace local candidates under fixed rules~\citep{tanese,islandmodel}, and dense communication in multi-agent LLM systems drives ideas to converge~\citep{diversitycollapse,sparsedebate}. Quality diversity methods maintain diverse solutions through predefined descriptors and an archive~\citep{mapelites,noveltysearch,qdaif}. In \poly{}, agent tracks differ through assigned directions in natural language. At scheduled migrations, each agent track's orchestrator evaluates each migrant candidate and decides whether to ignore, combine, or adopt it. The agent track then keeps its assigned direction throughout the run.

\section{\stave{}: An Extensible and Composable Infrastructure}
\label{sec:stave}

\begin{figure*}[t]
\centering
\includegraphics[width=\textwidth]{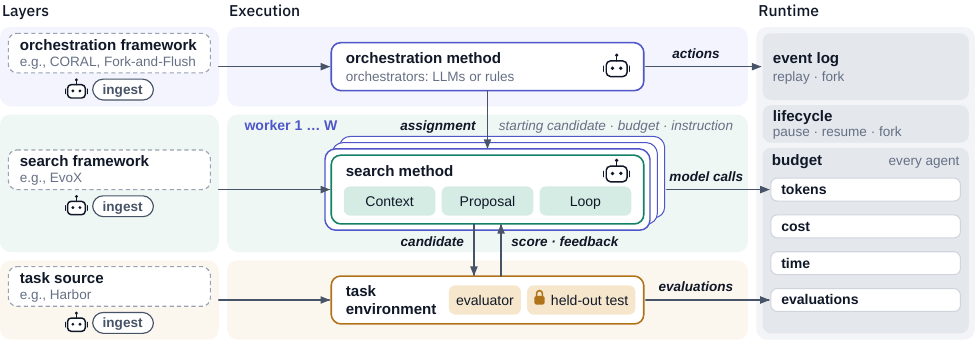}
\caption{Architecture of \stave{}. \emph{Layers} (left): a coding agent wraps the source code of each method in a command line interface and describes the method by layers and modules, and ingests each task environment through a similar process. \emph{Execution} (middle): the orchestration method starts assignments on $W$ workers running the search method, and the task environment evaluates their candidates. \emph{Runtime} (right): logs every action of the execution, enforces a shared budget across all agents, and can pause, resume, or fork a run.}
\label{fig:stave}
\end{figure*}

\stave{} is an infrastructure organized into \emph{layers}, \emph{execution}, and \emph{runtime}~(Figure~\ref{fig:stave}).

\textbf{Layers.}
\stave{} has three layers: multi-agent orchestration, single-agent search, and a task environment. Multi-agent orchestration organizes how several agents work together, single-agent search improves a candidate over rounds, and the task environment defines the problem and its evaluator. Each single-agent search method has three modules: \emph{Context} (what the agent sees), \emph{Proposal} (how it proposes candidates), and \emph{Loop} (how rounds are organized). This abstraction accommodates diverse single-agent search designs. Following CLI-Anything~\citep{clianything}, a coding agent such as Claude Code or Codex ingests each method by wrapping its source code in a command line interface (CLI) and connecting it to our common task interface and orchestration protocol~(Appendix~\ref{app:stave-method}). For single-agent search, the coding agent also records which source files and prompts implement each module. Task environments are ingested through format plug-ins or a coding agent that wraps the original evaluator. Each \emph{ingested} layer runs its source code and passes automated tests and replay checks against the source. Across three methods on two tasks, ingested runs score within 3.3\% of \emph{native} runs using the original setup~(Appendix~\ref{app:stave-method}), confirming that ingestion preserves native behavior. New methods and task environments can be ingested through the same workflow, making \stave{} \emph{extensible}.

\textbf{Execution.}
Each run executes a single-agent search method on a task environment, optionally under a multi-agent orchestration method. When used, the multi-agent orchestration method receives evaluated candidates and their scores from each single-agent search run. Between search rounds, it coordinates these runs via a standardized interface by specifying inputs such as initial or shared candidates, budgets, and instructions. This interface separates the two layers from each other's internal code. As a result, any ingested multi-agent orchestration method can coordinate any ingested single-agent search method. Within single-agent search, each of the three modules can also be replaced independently. This design makes methods in \stave{} \emph{composable}. Experiments can therefore vary a single layer or module while holding all others constant, allowing us to attribute score differences directly to that change.

\textbf{Runtime.}
Every run records its resource usage against a budget shared by all its agents, measured in evaluations, tokens, costs, or time~(Appendix~\ref{app:stave-runtime}). This ensures that methods of any structure are compared under the same budget. The runtime also logs every action and evaluation and can fork a new run from this log. Runs that differ only in a later setting can then share earlier search rounds and start from identical histories.

\subsection{Module Ablation of Single-Agent Search}
\label{sec:single}

Recent frameworks attribute their gains to specific designs in single-agent search, such as notes, skills, shared directories, and reflection. To test the impact of these designs, we replace one module of CORAL or SwarmResearch at a time with a lightweight version~(Appendix~\ref{app:modules}). In these lightweight versions, Context provides only the task description, the parent candidate with its evaluation feedback, and short summaries of earlier candidates. Proposal makes a fresh LLM agent call to improve the parent candidate. Loop then evaluates the new candidate and selects the next parent from the top-scoring candidates. We define \emph{\mono{}} as the single-agent search method in which all three modules use these lightweight versions. On cs45, a graph partitioning task from FrontierCS, replacing any single module changes the mean score by at most 0.023, while \mono{} reaches 0.464 and outperforms both full methods~(Figure~\ref{fig:modules}a,~b). On this task, the added components therefore contribute little on their own. Heavier single-agent search methods spend more tokens per candidate. Across four methods and nine tasks, however, run scores are positively associated with the number of evaluated candidates (rank correlation $0.35$, Figure~\ref{fig:modules}c). Under a constrained token budget, \mono{} evaluates more candidates. Across the nine tasks, it matches or outperforms the best existing method on six and stays within 2\% on the other three~(Tables~\ref{tab:main} and~\ref{tab:kernel}).

\subsection{Multi-Agent Orchestration}
\label{sec:existing}

\begin{figure*}[t]
\centering
\includegraphics[width=\textwidth]{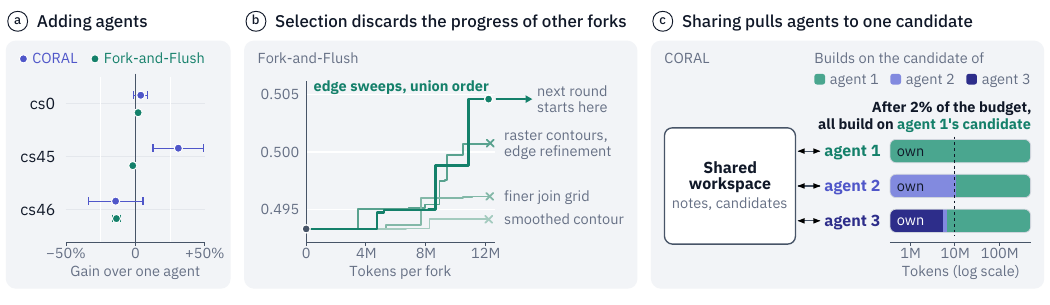}
\caption{(a)~On three tasks, adding agents helps on some and hurts on others ($\pm$: standard deviation). (b)~Fork-and-Flush keeps the best fork and discards the different changes of the others. (c)~In a shared workspace, all CORAL agents build on one candidate after 2\% of the budget, and the other approaches stop developing.}
\label{fig:multiagent}
\end{figure*}

\textbf{Multi-agent orchestration lacks consistent gains.}
To test whether existing multi-agent orchestration methods outperform their single-agent search counterparts, we keep the underlying single-agent search method fixed and vary the number of agents~(Appendix~\ref{app:settings-baselines}). Specifically, we compare three-agent CORAL against single-agent CORAL, and Fork-and-Flush over four \mono{}s against the \mono{} alone. Three CORAL agents change the score by $-39\%$ to $+31\%$ across eight tasks, and Fork-and-Flush by $-14\%$ to $+13\%$~(Figure~\ref{fig:multiagent}a, Table~\ref{tab:main}). Thus, these multi-agent orchestration methods do not consistently outperform their single-agent counterparts.

\textbf{Continuous sharing causes early convergence.}
When agents share candidates continuously or receive parents from a central orchestrator, one leading candidate quickly dominates the entire team. Every agent sees this candidate and builds on it, leaving other approaches unexplored. In the CORAL run of Figure~\ref{fig:multiagent}c, all three agents converge on one candidate after just 2\% of the budget, before distinct approaches have time to mature.
In SwarmResearch, the near-greedy orchestrator~\citep{swarmresearch} assigns every agent's parent, leading all agents to build on one candidate within 9\% to 20\% of the budget on FrontierOR. TTC notes that communicating agents may converge in this way and models it as herding~\citep{ttc}.

\textbf{Winner-take-all selection discards developing solutions.}
Some methods isolate agents during a round, but at synchronization points they keep only the top candidate and reset all agents to it, or overwrite weaker branches with top-scoring ones. Because each candidate is kept or discarded whole, useful improvements inside slightly lower-scoring candidates are lost. On cs167, Fork-and-Flush runs four branches in parallel and keeps only the best one, discarding a runner-up that trails by 0.004 along with its distinct improvements~(Figure~\ref{fig:multiagent}b). Similarly, Forgetting~\citep{forgetting} resets every agent to the team's best candidate.

Both continuous sharing and winner-take-all selection limit multi-agent gains over single-agent search. The challenge for multi-agent orchestration is thus to let agents develop distinct approaches in isolation while still benefiting from each other's progress.

\section{\poly{}}
\label{sec:method}

\begin{figure*}[t]
\centering
\includegraphics[width=\textwidth]{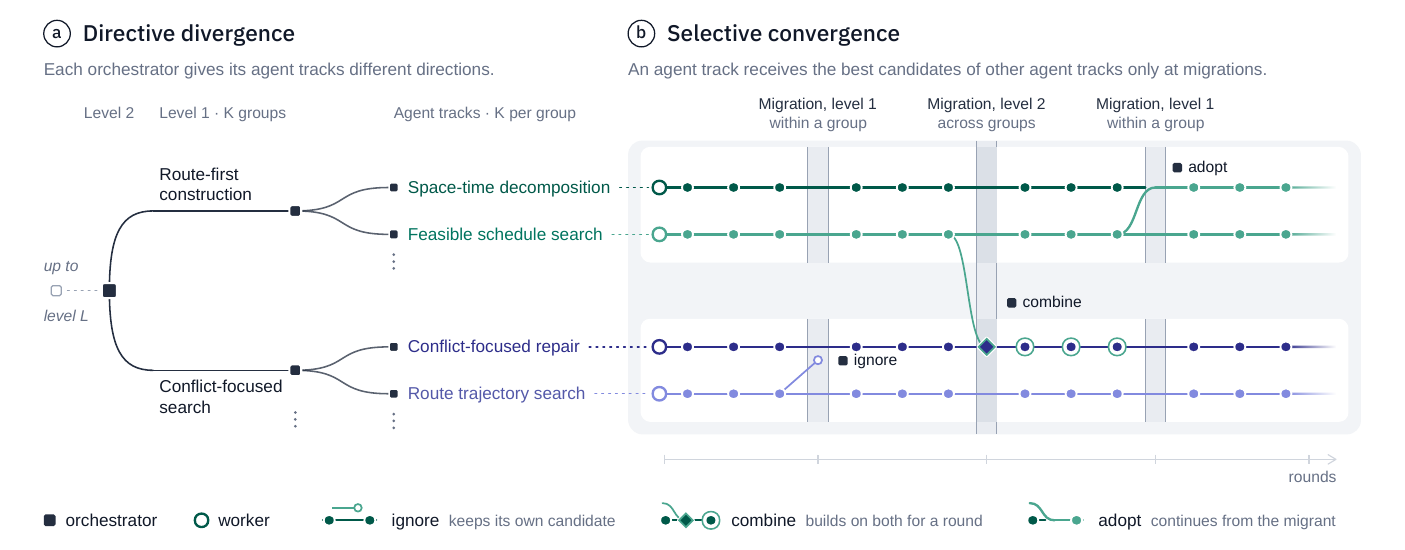}
\caption{\poly{}. (a)~Upper orchestrators assign directions hierarchically, first to groups and then to agent tracks. (b)~Each row is an agent track and each dot a candidate. At a migration, each agent track orchestrator ignores, combines or adopts each migrant based on its agent track's direction.}
\label{fig:method}
\end{figure*}

In \stave{}, \poly{} operate as an orchestration method over the \mono{} and coordinate parallel agent tracks in separate workspaces~(Figure~\ref{fig:method}). Each \emph{agent track} consists of a \emph{worker} running \mono{}, an orchestrator, and a workspace. The worker iteratively proposes improved candidates inside the workspace, which keeps the track's files and candidates isolated from other tracks. Agent tracks are organized into groups under a hierarchy of orchestrators: a top orchestrator above the groups, a group orchestrator for each group, and an agent track orchestrator for each agent track~(Figure~\ref{fig:method}a). With $L=2$ levels of upper orchestrators and $K$ children per upper orchestrator, a run has $W=K^L$ agent tracks. Orchestrators and workers are LLM agents like Codex. Orchestrators' tokens count against the shared budget.

\poly{} introduce two mechanisms. Under directive divergence, upper orchestrators subdivide the task into distinct directions down the hierarchy before the search starts~(Section~\ref{sec:dd}). Each agent track then searches in isolation along its assigned direction. Under selective convergence, each agent track receives the best candidates from other agent tracks as migrants at scheduled migrations, and its agent track orchestrator decides whether to ignore, combine, or adopt each migrant based on its direction~(Section~\ref{sec:sc}). A run ends when the shared budget is spent, returning the best candidate across all agent tracks~(Appendix~\ref{app:procedure}).

\subsection{Directive Divergence}
\label{sec:dd}

Agents that share candidates soon converge on one approach~(Section~\ref{sec:existing}). Directive divergence therefore separates the agent tracks in two ways. First, each agent track searches in its own workspace and cannot see candidates from other agent tracks before a migration. Second, before the search starts, the upper orchestrators assign each agent track a distinct \emph{direction}, a natural-language statement specifying a core solution strategy without seeing any candidate or score~(Appendix~\ref{app:directions}). With two levels of upper orchestrators, the top orchestrator reads the task and assigns each group a distinct direction. Each group orchestrator then reads its group's direction and subdivides it into distinct directions for its agent tracks. When the hierarchy extends to more levels, additional levels of group orchestrators similarly read their assigned directions and subdivide them for smaller groups before directions reach the agent tracks. Agent tracks in separate groups thus pursue broadly distinct approaches. Each direction is assigned once~(Appendix~\ref{app:directions}). During the search, the worker sees its agent track's direction in every round, and the direction stays fixed throughout the run, including after migrations.

\subsection{Selective Convergence}
\label{sec:sc}

Selective convergence exchanges candidates only at scheduled migrations and lets each agent track orchestrator decide whether to ignore, combine, or adopt each migrant~(Figure~\ref{fig:method}b).

\textbf{Schedule.}
Migrations occur at predefined points during a run. Migrations happen frequently within each group to share progress among related directions, and less frequently across groups to share progress among more distant directions. Both within-group and cross-group migrants go through the same decision step at the receiving agent track orchestrator.

\textbf{Migrants.}
At a within-group migration, an agent track receives the best candidate from every other agent track in its group. At a cross-group migration, it receives the best candidate from every other group. Each migrant includes its code, score, summary, last change, and the direction of its originating agent track. This information lets the \emph{receiving orchestrator} evaluate a migrant beyond its score.

\textbf{Orchestrator decisions.}
For each migrant, the receiving orchestrator chooses whether to \emph{ignore}, \emph{combine}, or \emph{adopt} it. Ignoring a migrant leaves the workspace unchanged. Combining a migrant pairs it with the agent track's best candidate for the next round. The worker starts from the higher-scoring one and reads the other as a reference, guided by a note from the receiving orchestrator on what to integrate. Adopting a migrant adds it directly to the agent track's workspace, so the worker continues from that candidate if it is the highest-scoring one. Because a score alone cannot show whether a migrant fits an assigned direction, the receiving orchestrator inspects the migrant alongside the agent track's direction and progress. It can thus ignore a higher-scoring migrant that adds nothing new, or combine one that offers a useful improvement the agent track lacks~(Section~\ref{sec:analysis-sc}). Even after combining or adopting a migrant, the agent track keeps its fixed direction and continues improving candidates along that direction.

\setcounter{topnumber}{\savedtopnumber}\setcounter{totalnumber}{\savedtotalnumber}\setcounter{bottomnumber}{\savedbottomnumber}
\section{Experiments}
\label{sec:experiments}

\subsection{Experimental Setup}
\label{sec:setup}

\textbf{Tasks.}
We use four computer science tasks, four operations research tasks and one kernel task~(Appendix~\ref{app:tasks}), in which every candidate is a program. The computer science tasks come from FrontierCS~\citep{frontiercs} (cs0, cs45, cs46 and cs167) and are scored between 0 and 1. The operations research tasks come from FrontierOR~\citep{frontieror} (martin, wang, wu and roberti) and are scored against benchmark reference solutions, where scores can exceed 1 and candidate programs call no solver. Higher is better on these eight tasks. On the \emph{kernel task}~\citep{anthropickernel}, a program for a simulated machine is scored in processor cycles, so lower is better.

\textbf{Methods and budget.}
We compare \poly{} with the \mono{}, Fork-and-Flush~\citep{forkflush} over the \mono{} as a multi-agent control, and three published methods ingested into \stave{}: CORAL~\citep{coral} (with one and three agents), SwarmResearch~\citep{swarmresearch}, and EvoX~\citep{evox}. Under the Codex harness, all methods use the same model and shared token budget across all agents: \luna{} with 200M tokens on the eight FrontierCS and FrontierOR tasks and 500M tokens on the kernel task, and \sol{} with 1B tokens on the kernel task. On cs0 (polyomino packing), \poly{} also run with Claude Sonnet~5.5 in Claude Code with 500M tokens. All models run at high reasoning effort. In the main setting, \poly{} use two levels with $K=3$: nine agent tracks in three groups. Migration occurs within each group every tenth of the budget and across groups every quarter~(Appendix~\ref{app:settings-poly}). These are defaults, not specifically tuned on these tasks.

\textbf{Scores.}
Each run is scored by the best candidate found within the budget. On FrontierOR, this final candidate is evaluated five times after the search. We report the mean and standard deviation across at least two runs. In Tables~\ref{tab:main} and~\ref{tab:kernel}, bold marks the best score and underline the second best, and the last row gives the change from the best of EvoX, CORAL, and SwarmResearch.

\subsection{Main Results}
\label{sec:results}

\begin{table*}[!t]
\centering
{\footnotesize
\shadedtable
\renewcommand{\sdn}[2]{\makebox[\sdw][l]{\scriptsize\,$\pm$\,#1}}%
\cellwidths{0.000}{0.000}\settowidth{\sdw}{\scriptsize\,$\pm$\,0.000}%
\fulltab{10}{lccccccccc}{
\toprule
\tstrut \multirow{4}{*}[0pt]{Method} & \multicolumn{4}{c}{FrontierCS $\uparrow$} & & \multicolumn{4}{c}{FrontierOR $\uparrow$} \\
\cmidrule(lr){2-5}\cmidrule(lr){7-10}
\tstrut & cs0 & cs45 & cs46 & cs167 & & martin & wang & wu & roberti \\
& \gloss{polyomino} & \gloss{graph} & \gloss{job shop} & \gloss{polygon} & & \gloss{berth} & \gloss{freight} & \gloss{lot} & \gloss{fixed-charge} \\
\bstrut & \gloss{packing} & \gloss{partitioning} & \gloss{scheduling} & \gloss{enclosure} & & \gloss{scheduling} & \gloss{routing} & \gloss{sizing} & \gloss{transportation} \\
\midrule
\tstrut EvoX & \ms{0.827}{0.007}{2} & \ms{0.431}{0.035}{2} & \ms{0.085}{0.001}{2} & \ms{0.536}{0.005}{2} & & \ms{0.647}{0.356}{2} & \ms{0.897}{0.047}{2} & \ms{0.816}{0.041}{2} & \ms{1.262}{0.451}{2} \\
CORAL & \ms{0.790}{0.037}{2} & \ms{0.340}{0.047}{2} & \ms{0.077}{0.015}{2} & \ms{0.506}{0.076}{2} & & \ms{0.461}{0.145}{2} & \ms{0.895}{0.026}{2} & \ms{0.482}{0.474}{2} & \ms{0.910}{0.042}{2} \\
CORAL (3 agents) & \ms{0.820}{0.008}{2} & \ms{0.445}{0.006}{2} & \ms{0.066}{0.008}{2} & \ms{0.457}{0.060}{2} & & \ms{0.298}{0.042}{2} & \ms{0.862}{0.023}{2} & \ms{0.292}{0.301}{2} & \ms{1.020}{0.182}{2} \\
SwarmResearch & \ms{0.812}{0.003}{2} & \ms{0.453}{0.001}{2} & \ms{0.083}{0.007}{2} & \ms{0.508}{0.003}{2} & & \ms{0.751}{0.170}{2} & \ms{0.890}{0.037}{2} & \ms{0.973}{0.155}{2} & \ms{1.158}{0.012}{2} \\
\bstrut Fork-and-Flush & \ums{0.853}{0.000}{2} & \ms{0.455}{0.003}{2} & \ms{0.082}{0.002}{2} & \ums{0.558}{0.022}{2} & & \ums{0.831}{0.267}{3} & \ums{0.914}{0.006}{2} & \ums{1.080}{0.002}{2} & \ums{1.274}{0.138}{2} \\
\ours \tstrut \mono{} & \ms{0.837}{0.004}{2} & \bms{0.464}{0.001}{2} & \ums{0.095}{0.002}{2} & \ms{0.536}{0.046}{2} & & \ms{0.744}{0.221}{2} & \ms{0.881}{0.071}{2} & \ms{0.957}{0.200}{2} & \ms{1.269}{0.162}{2} \\
\ours \bstrut \poly{} & \bms{0.860}{0.008}{3} & \ums{0.462}{0.001}{3} & \bms{0.098}{0.001}{3} & \bms{0.567}{0.003}{3} & & \bms{0.883}{0.125}{4} & \bms{0.920}{0.004}{2} & \bms{1.130}{0.032}{2} & \bms{1.367}{0.012}{2} \\
\tstrut\bstrut \emph{vs.\ best existing} & \wide{$+4.0\%$} & \wide{$+1.9\%$} & \wide{$+15.0\%$} & \wide{$+5.8\%$} & & \wide{$+17.6\%$} & \wide{$+2.6\%$} & \wide{$+16.1\%$} & \wide{$+8.3\%$} \\
\bottomrule
}
\caption{Scores on FrontierCS and FrontierOR, mean $\pm$ standard deviation.}
\label{tab:main}
}

\vspace{10pt}

{\small
\shadedtable
\setlength{\tabcolsep}{2.5pt}
\renewcommand{\sdn}[2]{\makebox[\sdw][l]{\scriptsize\,$\pm$\,#1}}%
\cellwidths{0{,}000.0}{000.0}\settowidth{\sdw}{\scriptsize\,$\pm$\,000.0}%
\fulltab{8}{lccccccc}{
\toprule
\tstrut \multirow{2}{*}[-1.5pt]{Method} & \multicolumn{4}{c}{\sol{} $\downarrow$} & \multicolumn{3}{c}{\luna{} $\downarrow$} \\
\cmidrule(lr){2-5}\cmidrule(lr){6-8}
\tstrut\bstrut & 100M & 200M & 500M & 1B & 100M & 200M & 500M \\
\midrule
\tstrut EvoX & \ms{1{,}033.5}{0.7}{2} & \ms{1{,}033.5}{0.7}{2} & \ms{1{,}033.5}{0.7}{2} & \ms{1{,}033.5}{0.7}{2} & \ms{2{,}120.5}{0.7}{2} & \ms{2{,}120.5}{0.7}{2} & \ms{2{,}120.5}{0.7}{2} \\
CORAL  & \ms{1{,}024.5}{24.7}{2} & \ms{1{,}013.5}{29.0}{2} & \ms{970.0}{5.7}{2} & \ms{966.0}{2.8}{2} & \ms{2{,}010.0}{7.1}{2} & \ms{1{,}923.5}{17.7}{2} & \ms{1{,}845.0}{7.1}{2} \\
CORAL (3 agents) & \ms{1{,}077.0}{21.2}{2} & \ms{1{,}007.5}{20.5}{2} & \ms{983.0}{17.0}{2} & \ms{974.5}{9.2}{2} & \ms{1{,}830.0}{106.1}{2} & \ms{1{,}739.5}{208.6}{2} & \ms{1{,}479.0}{33.9}{2} \\
SwarmResearch  & \ms{1{,}104.5}{4.9}{2} & \ms{1{,}066.5}{47.4}{2} & \ms{1{,}009.0}{49.5}{2} & \ms{995.0}{43.8}{2} & \ms{1{,}921.0}{340.8}{2} & \ms{1{,}752.5}{290.6}{2} & \ms{1{,}572.0}{195.2}{2} \\
\bstrut Fork-and-Flush & \ums{971.0}{9.9}{2} & \ms{968.0}{11.3}{2} & \ums{959.5}{3.5}{2} & \ums{954.0}{2.8}{2} & \ums{1{,}491.0}{11.3}{2} & \ums{1{,}370.0}{38.2}{2} & \ums{1{,}367.0}{36.8}{2} \\
\ours \tstrut \mono{} (ours)  & \bms{965.0}{26.9}{2} & \ums{964.0}{28.3}{2} & \ms{963.5}{29.0}{2} & \ms{963.5}{29.0}{2} & \ms{1{,}593.0}{261.6}{2} & \ms{1{,}469.5}{87.0}{2} & \ms{1{,}416.0}{86.3}{2} \\
\ours \bstrut \poly{} (ours)  & \ms{973.5}{17.7}{2} & \bms{957.5}{6.4}{2} & \bms{931.5}{19.1}{2} & \bms{906.0}{2.8}{2} & \bms{1{,}453.5}{20.5}{2} & \bms{1{,}291.0}{121.6}{2} & \bms{1{,}264.0}{110.3}{2} \\
\tstrut\bstrut \emph{vs.\ best existing} & \wide{$-5.0\%$} & \wide{$-5.0\%$} & \wide{$-4.0\%$} & \wide{$-6.2\%$} & \wide{$-20.6\%$} & \wide{$-25.8\%$} & \wide{$-14.5\%$} \\
\bottomrule
}
\caption{Kernel task: processor cycles after each number of tokens, mean $\pm$ standard deviation.}
\label{tab:kernel}
}
\end{table*}

\begin{figure}[t]
\centering
\includegraphics[width=\textwidth]{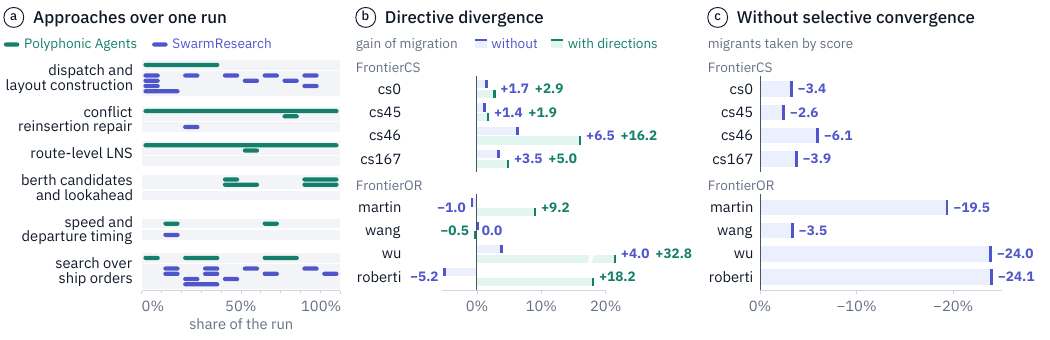}
\vspace{-18pt}
\caption{(a)~On martin, the agent tracks of \poly{} sustain one approach across long stretches, while SwarmResearch repeatedly picks up and drops approaches. (b)~Migration yields larger gains with directions than without. (c)~Without selective convergence, when every migrant joins the agent track, the score falls on all eight tasks.}
\vspace{-10pt}
\label{fig:diversity}
\end{figure}

\textbf{FrontierCS and FrontierOR tasks.}
\poly{} outperform the existing methods and Fork-and-Flush on all eight tasks~(Table~\ref{tab:main}). The gain of \poly{} over the best existing method is largest on martin, wu, and cs46, from 15.0\% to 17.6\%, and smallest on cs45 and wang, below 3\%. On cs45, most agent tracks reach a strong approach~(Section~\ref{sec:width-depth}), leaving less room for multiple directions to add value. On cs0 (polyomino packing), \poly{} with Claude Sonnet~5.5~(Section~\ref{sec:setup}) reach a mean density of 99.1\% on the official instances~(Figure~\ref{fig:teaser}b), the highest result reported to our knowledge.

\textbf{Ablations.}\label{sec:ablation}
Figures~\ref{fig:diversity}b and~\ref{fig:diversity}c further show the effectiveness of both mechanisms~(Appendix~\ref{app:settings-poly}). For directive divergence, migration raises the score by 10.7\% on average with assigned directions, compared with 1.4\% without them, and gains more with directions on most tasks~(Figure~\ref{fig:diversity}b), showing that distinct directions are needed for migration to yield large gains. Independent \mono{}s with the same number of agent tracks score 6.1\% lower on average. For selective convergence, we replace the receiving orchestrator with a score rule: every migrant joins the receiving agent track, and the worker continues from a migrant only when it scores highest. Scores then fall on all eight tasks by 2.6\% to 24.1\%, below the \mono{} on six of them~(Figure~\ref{fig:diversity}c). A rule-based combination variant that removes the receiving orchestrator while keeping combination narrows this drop to 3.0\% on average across eight tasks, showing that combination itself is beneficial while the receiving orchestrators provide additional value beyond a simple combination rule (Appendix~\ref{app:migration}).

\textbf{Kernel task.}
\poly{} achieve the best final score with both models~(Table~\ref{tab:kernel}). With \sol{}, \poly{} end at 906.0 cycles~(Figure~\ref{fig:teaser}a), 6.2\% below CORAL, the best existing method, and pass CORAL's final score after 14\% of the budget. Figure~\ref{fig:teaser}a also includes the results of~\citet{anthropickernel},~\citet{sla}, and~\mbox{\citet{coral}}. With \luna{}, \poly{} end at 1{,}264.0 cycles after 500M tokens, 14.5\% below the best existing method. With \sol{}, the \mono{} reaches its final score within the first quarter of the budget and does not improve afterward, while \poly{} keep improving until the end.

\textbf{Gains from orchestration.}
On FrontierOR, a single \mono{} is within 2\% of the best existing method. Over the \mono{}, \poly{} improve scores by up to 19\% on seven of the eight FrontierCS and FrontierOR tasks, and outperform it on the kernel task with both models~(Table~\ref{tab:kernel}). On cs45, the two score similarly (0.462 and 0.464), because a single agent track already reaches a strong approach here~(Section~\ref{sec:width-depth}). Because \poly{} use the \mono{} as their worker, these gains come from orchestration. Fork-and-Flush, using the same search method, outperforms the \mono{} on six tasks but trails \poly{} on all eight.

\subsection{Effects of Directive Divergence}
\label{sec:analysis-dd}

To isolate the effect of directive divergence, we compare runs of \poly{} with and without assigned directions, using four agent tracks per run~(Appendix~\ref{app:settings-poly}). We label each agent track's best candidate with its approach, such as shifting-bottleneck construction or tabu search on critical blocks for job shop scheduling~(Appendix~\ref{app:directions}). Across cs0, cs45, cs46, cs167, and martin, runs average 3.2 distinct approaches with directions, compared with 2.2 without. Directions increase the number of distinct approaches on cs0, cs46, and martin, and leave it unchanged on cs45 and cs167. On martin, all four agent tracks without directions anneal the order of ships, whereas four with directions develop three distinct types of algorithms. Assigned directions thus change which approach each agent track takes.

Agent tracks also maintain their approaches throughout a run. Figure~\ref{fig:diversity}a shows the approach pursued in each tenth of a run on martin~(Appendix~\ref{app:directions}). In \poly{}, 3.5 distinct approaches are developed per tenth on average, and two agent tracks each sustain one approach from the first tenth to the last. SwarmResearch develops 1.8 approaches per tenth. Its 27 agents each run for only one or two tenths, so approaches are repeatedly picked up and dropped. Moreover, agent tracks follow their assigned directions: of the 16 agent tracks across the four FrontierCS tasks, 10 implement their directions fully and 4 implement only part of them. Separate workspaces isolate the agent tracks, while assigned directions keep their approaches distinct and persistent.

\subsection{Effects of Selective Convergence}
\label{sec:analysis-sc}

To isolate the effect of selective convergence, we compare runs starting migration at round 25 against controls forked from the same first 25 rounds without migration~(Appendix~\ref{app:settings-poly}).

\textbf{Orchestrator decisions on migrants.}
At a cost of only 2.1\% of the shared budget, receiving orchestrators combine useful migrants while filtering out redundant ones. Across 761 migrants, they combine 58\%, ignore 38\%, and adopt only 4\%~(Figure~\ref{fig:combination}b). In particular, they avoid wasting rounds on candidates already seen by the receiving track, ignoring 61\% of repeated migrants compared with 30\% of first-time migrants. Round outcomes are consistent with these decisions: combining a first-time migrant produces a new best candidate in 25\% of rounds, beating ordinary rounds without migration (21\%), whereas combining a repeated migrant succeeds in only 11\%~(Figure~\ref{fig:combination}c). Appendix~\ref{app:migration} examines three examples.

\textbf{Candidate combinations.}
A combination integrates code from both candidates. Depending on whether the round starts from the migrant or the agent track's own candidate, 71\% to 88\% of combined candidates contain code unique to the reference candidate~(Figure~\ref{fig:combination}a). Without migration, no candidate contains code unique to another agent track.

\textbf{Convergence on a shared candidate.}
Through these decisions, the agent tracks converge, mostly by combining. A median of 13 rounds after migration starts, all four agent tracks build on one candidate from the \emph{leader}, the agent track that led when migration started. Most agent tracks then keep developing this shared candidate along their own directions. By the end of most runs, the final best candidate incorporates code from all four agent tracks.

\begin{figure*}[!htb]
\centering
\vspace{-10pt}
\includegraphics[width=.9\textwidth]{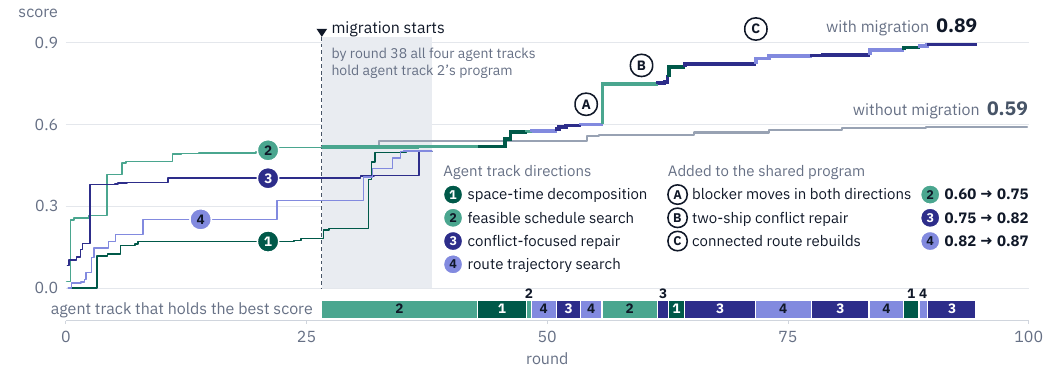}
\vspace{-10pt}
\caption{A run on martin with migration from round 25. Thin curves: best score of each agent track. Thick curve: best score of the run, colored by the agent track that holds it. Gray: its control without migration. A to C: added improvements.}
\vspace{-4pt}
\label{fig:martin}
\end{figure*}

\textbf{Berth scheduling case.}
Figure~\ref{fig:martin} shows the \poly{} run from Figure~\ref{fig:diversity}a alongside the same run without migration. At round 25, the four agent tracks hold four distinct approaches. Agent track~2 leads with 0.52 under a direction exploring feasible schedules. By round 38, all four agent tracks build on its candidate, and each extends it along its own direction: agent track~2 corrects an annealing move (0.60 to 0.75), agent track~3 adds a repair for two-ship conflicts (0.75 to 0.82), and agent track~4 adds rebuilding of connected routes (0.82 to 0.87). The run ends at 0.89, compared with 0.59 without migration. Across runs on martin, migration with directions raises the mean score by 51.0\%, whereas without assigned directions it raises the mean score only from 0.648 to 0.672~(Figure~\ref{fig:diversity}b).

\textbf{Gains across tasks.}
A similar pattern holds across tasks~(Appendix~\ref{app:migration}, Figure~\ref{fig:contributors}). With migration, every one of the four agent tracks sets a new best score for the run on seven of the eight tasks, whereas without migration a single agent track accounts for every new best score on five tasks. Agent tracks other than the leader supply a median of 49\% of the score gain after round 25, compared with 0\% without migration. After migration, the agent tracks thus build on one candidate while continuing to improve it along their assigned directions.

\subsection{Scaling Search Width and Depth}
\label{sec:width-depth}

Under a fixed budget, \poly{} can run more agent tracks or run more rounds per track. We call the number of tracks the \emph{width} $W$ and the number of rounds per track the \emph{depth} $D$. Because total evaluations scale with $WD$, a fixed budget creates a direct trade-off between width and depth. We study this trade-off across tasks and budgets to see when wider search helps and how to set $W$ and $D$ in practice.

\begin{figure*}[!htb]
\centering
\vspace{-10pt}
\includegraphics[width=\textwidth]{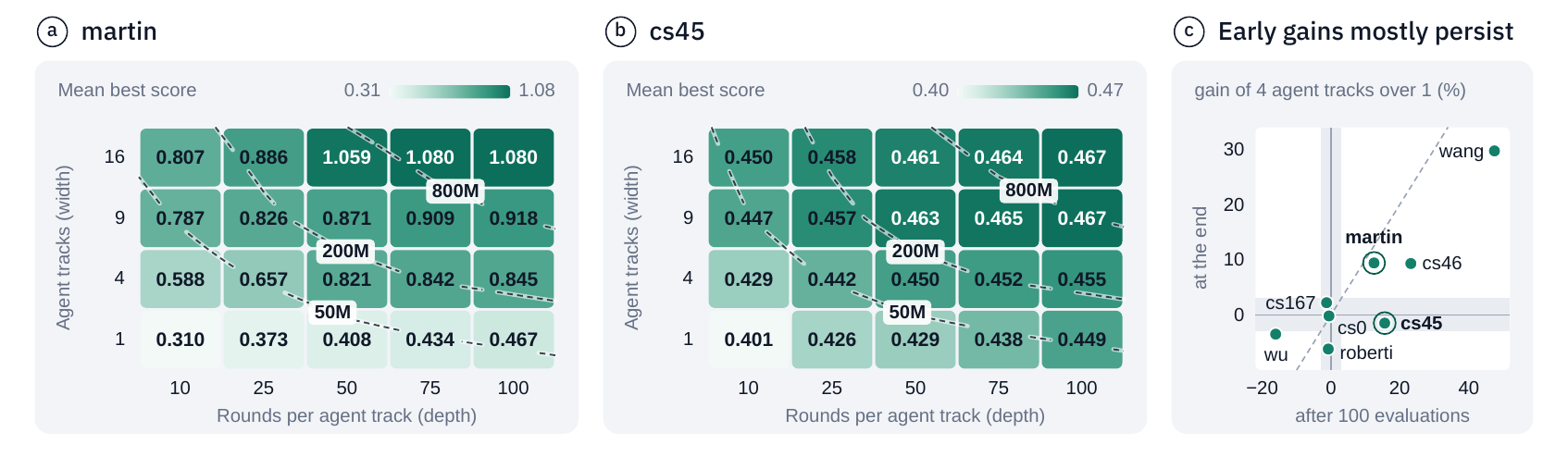}
\vspace{-15pt}
\caption{Width and depth. (a)~martin, (b)~cs45: mean best score. Dashed: equal total tokens. (c)~Gain of four agent tracks over one without migration, after 100 evaluations and at the end, across all eight tasks. Dashed: equal gains. Gray: within 3\%.}
\label{fig:width-depth}
\end{figure*}

\textbf{The best width depends on the task.}
Running four agent tracks for 25 rounds each reaches 0.657 on martin, compared with 0.467 for running one track for 100 rounds~(Figure~\ref{fig:width-depth}a). On cs45, the split has little effect: 0.442 compared with 0.449~(Figure~\ref{fig:width-depth}b). The difference lies in how rare strong approaches are. On martin and cs46, only 8\% and 16\% of individual tracks end within 5\% of the best score, so trying more directions raises the chance of finding a strong algorithm. On cs0 and cs45, more than half of the tracks reach that level, so a single deep track is already enough.

\textbf{The need for width shows early.}
In practice, we want to know whether a new task needs wide search before spending the entire budget. Comparing four tracks against one without migration isolates the effect of width alone, and the advantage of four tracks at 100 evaluations persists to the end on six of the eight tasks~(Figure~\ref{fig:width-depth}c). A small-budget run can therefore indicate whether a task benefits from more agent tracks.

\textbf{Width is the safer choice.}
To evaluate practical allocation strategies, we resample independent tracks from runs without migration and estimate the score of every width-depth split across budgets from 150 to 4{,}800 evaluations on martin, cs46, cs0, and cs45. The downside is asymmetric: using too few tracks loses 5\% to 20\% of the best score on martin and cs46, whereas using too many loses only about 1\% on cs0 and cs45. A simple heuristic works well across all four tasks: first add tracks of 25 rounds each up to 16, then spend any remaining budget on deeper runs. From 1{,}200 to 4{,}800 evaluations, this heuristic runs 16 tracks and stays within 2\% of the optimal split at every budget.

\FloatBarrier
\section{Conclusion}
\label{sec:conclusion}
Comparing methods under a matched budget in \stave{} clarifies what helps test-time search scale in practice. Keeping individual workers lightweight leaves more budget for evaluator feedback, while giving parallel tracks persistent directions lets them share and combine promising candidates without drifting into one approach. As \poly{} show, converging on a shared candidate can support progress when each track keeps adding complementary edits along its own direction. Our width and depth experiments also point to a useful asymmetry: running too few tracks can miss strong approaches on hard tasks, whereas running extra tracks costs very little even when a single deep search track suffices, making wider search a sensible default on our tasks. Extending \stave{} and \poly{} beyond automatic evaluators and fixed migration schedules is left to future work.

\clearpage

\FloatBarrier
\bibliographystyle{servicenow}
\bibliography{refs}

\vspace{15pt}
\appendix

\section*{Appendix}
\begingroup
\setlength{\parskip}{3pt}
\newcommand{\appsec}[1]{\noindent\hyperref[#1]{\makebox[1.6em][l]{\textbf{\ref*{#1}}}\textbf{\nameref*{#1}}}\dotfill\pageref*{#1}\par}
\newcommand{\appsub}[1]{\noindent\hspace*{1.6em}\hyperref[#1]{\makebox[2.4em][l]{\ref*{#1}}\nameref*{#1}}\dotfill\pageref*{#1}\par}
\appsec{app:stave}
\appsub{app:stave-overview}
\appsub{app:stave-protocol}
\appsub{app:modules}
\appsub{app:stave-env}
\appsub{app:stave-method}
\appsub{app:stave-compose}
\appsub{app:stave-runtime}
\appsec{app:procedure}
\appsec{app:tasks}
\appsub{app:tasks-fcs}
\appsub{app:tasks-for}
\appsub{app:tasks-kernel}
\appsec{app:settings}
\appsub{app:settings-poly}
\appsub{app:settings-baselines}
\appsub{app:settings-eval}
\appsec{app:directions}
\appsec{app:migration}
\endgroup
\clearpage

\section{\stave{}}
\label{app:stave}

\subsection{Overview}
\label{app:stave-overview}
\begin{figure}[t]
\centering
\includegraphics[width=\textwidth]{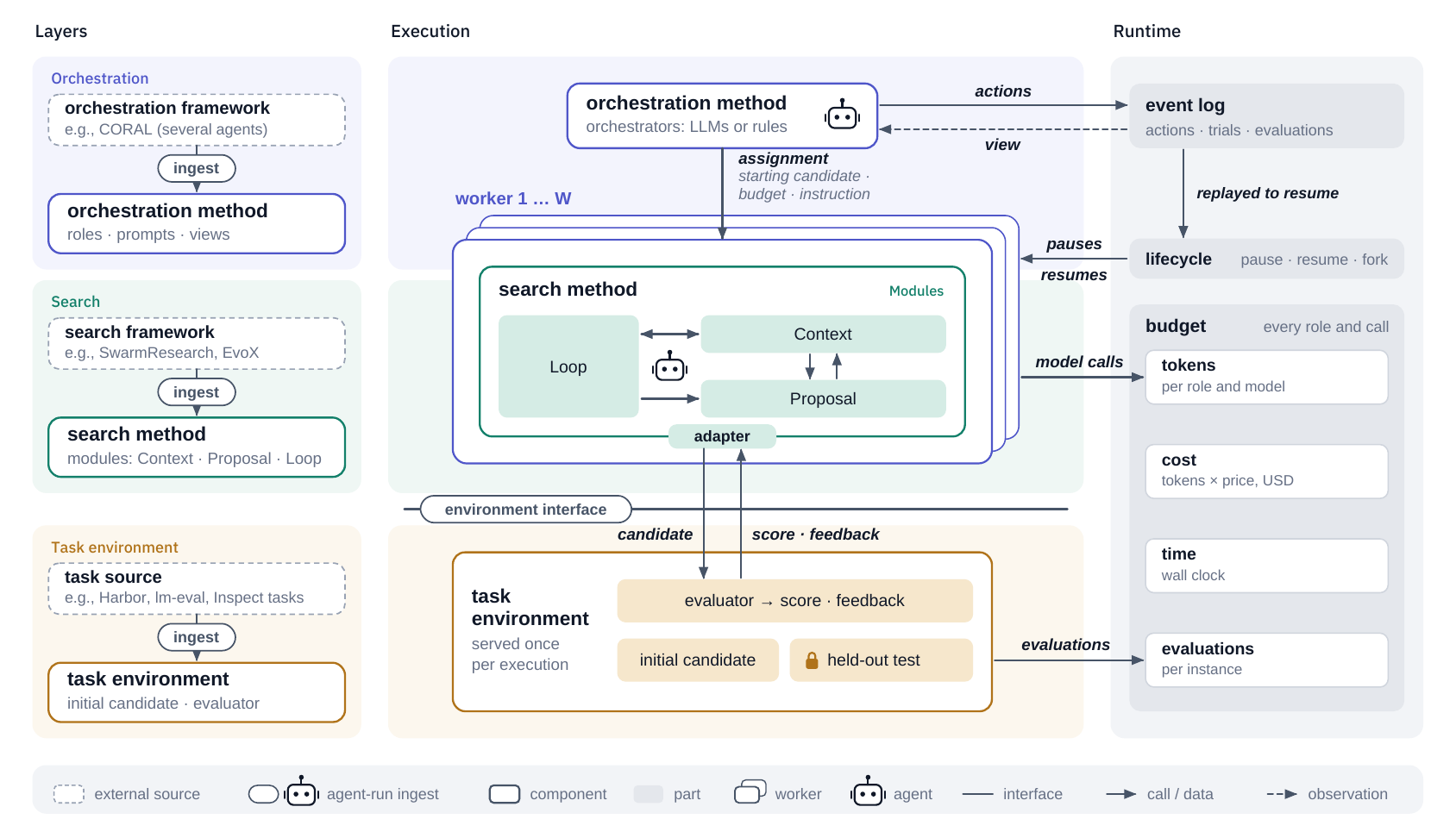}
\caption{\stave{} in full. Left: each layer, ingested from its source. Center: one execution combines one layer of each kind, and the orchestration method reaches the search method through an assignment. Right: the shared runtime with its event log, lifecycle and budget.}
\label{fig:stave-full}
\end{figure}

\stave{} has three layers: an orchestration method, a search method, and a task environment~(Figure~\ref{fig:stave-full}). A published method provides an orchestration method, a search method, or both. Each layer is ingested from its source. An execution runs a search method on an environment, optionally under an orchestration method. The orchestration method communicates with each search method through a fixed protocol~(Appendix~\ref{app:stave-protocol}), and the search method interacts with the environment through a single task interface. One runtime serves every execution~(Appendix~\ref{app:stave-runtime}), recording each run in an event log and tracking a shared budget across all agents.

\FloatBarrier

\subsection{Protocol}
\label{app:stave-protocol}

\textbf{Assignments.}
An orchestration method assigns work to a search method through an \emph{assignment}. An assignment specifies the starting candidate, which can be any candidate already evaluated in the run or the initial candidate of the environment. It can also supply additional candidates that the search method reads as references. Each assignment sets a budget in evaluations or tokens. An assignment can include an instruction that the search method reads after the task statement. An orchestration method starts an assignment on an idle search method, so a new assignment begins only after the previous one exits. It can also stop a running search method, which exports its best candidate before exiting. An assignment sets the inputs of a search method without altering its settings, which come from the search method's defaults and a configuration file recorded by the run.

\textbf{Events.}
Each evaluation returns to the orchestration method as an event carrying the candidate, its score, its feedback on each instance, and whether it improved on the candidate held by the search method. When the search method records a summary of its change, that summary is attached to the event. Each assignment ends with a stop event and its reason: the search method may have reached its own stopping criterion, exhausted its budget of evaluations or tokens, been stopped by the orchestration method, crashed, or been interrupted when the run paused or stopped.

\textbf{Evaluation.}
A search method submits a candidate to the environment and receives its score along with per-instance feedback. The feedback includes a status from a shared vocabulary, such as a time limit or a wrong answer. A search method sees only the training split, while the held-out test split, when present, stays hidden. The final score of a run follows the environment's scoring rule, such as the mean of five evaluations of the selected candidate. If a candidate has already been evaluated in the run, its cached result is returned from the log without costing another evaluation or drawing on the submitting assignment's budget.

\textbf{Views and operations.}
An orchestration method consists of one or more orchestrators, each implemented as an LLM agent or a program. An orchestrator acts solely through operations, such as starting or stopping a search method or posting a message to the log. The runtime checks each operation against the orchestrator's role and logs it, whether allowed or refused. An orchestrator can own a set of search methods, starting, stopping, and waiting for those methods alone. It is woken at points defined by its role, such as when all its search methods stop, after every $k$ evaluations, or when a message of a given type is posted. At each wake, it reads a \emph{view}, a text summary computed by the runtime from the event log. An orchestrator sees nothing beyond its views and keeps no state outside the log. Anything it needs to retain, it posts to the log and reads back at a later wake.

\textbf{State inside a search method.}
The context, memory, and workspace of an agent belong to the search method. Any coordination through shared state during search is therefore handled within the search method itself. For example, the agents of CORAL share one workspace inside a single search method. A search method can receive a workspace computed by the runtime from the log, containing the candidates, scores, feedback, and notes of one or more agents. Its agents can write notes into this workspace, and the runtime records each note in the log. An orchestrator can address a message, such as a direction, to a workspace. Nothing is pushed into a running agent; instead, the agent reads the message when it next inspects its workspace. Each search method decides which of these capabilities to use.

\subsection{Modules}
\label{app:modules}

A search method consists of three modules. \emph{Context} takes the task, the candidates and their evaluations, and produces what the agent sees. \emph{Proposal} takes what the agent sees and produces the next candidate. \emph{Loop} takes the evaluated candidates and organizes the rounds. It decides what is proposed next, when to evaluate and when to stop.

Ingesting a method writes a record for each module~(Appendix~\ref{app:stave-method}). The record states what the module needs, what it produces, and which source implements it. Each need names its producer and specifies whether the code fails without it, the method's mechanism requires it, or it affects quality alone. Each output names its format and its consumers. The source is a list of files, functions, and spans of text that agents read, such as prompt templates. The record of the Loop describes its steps and the handoffs between them, specifying what passes and through which channel. Every file that the method runs and every span of text that an agent reads is assigned either to one module or to the environment.

The module ablation in Section~\ref{sec:single} replaces one module of CORAL or SwarmResearch at a time with its lightweight version. The \emph{lightweight Context} shows the task statement, the selected parent candidate with its evaluation feedback, and short summaries of earlier candidates with their scores. In CORAL, it replaces notes, skills, shared directories, and periodic reflection. In SwarmResearch, it replaces a file of findings and resumed sessions. The \emph{lightweight Proposal} passes a single instruction to a fresh model call: improve the candidate and submit it for evaluation. It replaces separate steps for planning, editing, and research in CORAL, and a request for a fundamentally new idea in SwarmResearch. The \emph{lightweight Loop} repeats one sequence: propose, evaluate, record, and select the parent for the next proposal from the best-scoring candidates. It replaces a loop controller with periodic interrupts in CORAL (where interrupts pause and redirect the loop), and the Shepherd in SwarmResearch, which schedules waves of agents over shared findings. The search method in which all three modules are lightweight is the \mono{}.

The designs differ in how they spend the budget: about 2M tokens per candidate for CORAL and 0.2M for the \mono{}. Under the same token budget, the median run evaluates 90 candidates for CORAL, 274 for SwarmResearch, 638 for EvoX, and 1{,}011 for the \mono{}. Across nine tasks, each score divided by the best score on its task rises by 0.18 per tenfold increase in candidates evaluated, with a rank correlation of 0.35~(Figure~\ref{fig:modules}c).

\subsection{Ingesting a Task Environment}
\label{app:stave-env}

An environment consists of five parts. The \emph{candidate} is the artifact being improved, such as a program, a prompt, or an agent. The \emph{initial candidate} is its starting version. The \emph{metric} defines the score and whether higher or lower is better. The \emph{splits} are the instances that a method may use, with an optional held-out test split. The \emph{evaluator} runs a candidate and scores it. For example, in cs0, the candidate is a C++ program and the evaluator is the FrontierCS checker. An environment preserves the task and scoring rules of its source so that scores remain comparable to published results. It records every choice made on top of the source, such as which instances are used, along with the source location it follows.

A task following one of six standards (Harbor, Inspect, lm-eval, Gymnasium, OpenML, or the OpenEvolve program format) is ingested by a dedicated plug-in. A coding agent turns any other source into an environment. Where the source has its own evaluation script, the environment wraps it. Both routes end in the same checks. They confirm that the environment structure is valid and that a correct candidate scores better than an incorrect one. They also confirm that the held-out test split stays hidden from the method and that scores match the source evaluator. An independent review then compares the environment with its source and reports any fault that would block its use. Each final score is computed under the environment version used by the run, so later changes to a task leave earlier results valid. Appendix~\ref{app:tasks} describes the environments used in this paper.

\subsection{Ingesting a Method}
\label{app:stave-method}

\begin{figure}[t]
\centering
\includegraphics[width=\textwidth]{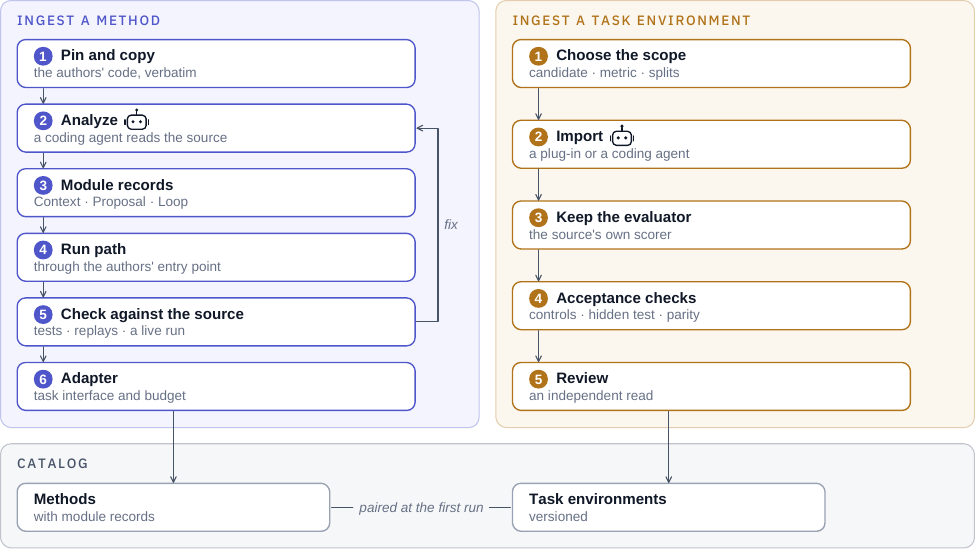}
\caption{\stave{} wraps the source code of a method with a coding agent and checks that the method behaves as published. \stave{} ingests a task environment through a plug-in or a coding agent and checks that it scores as its benchmark does.}
\label{fig:stave-workflow}
\end{figure}

A published method is ingested from its source code, pinned to a specific version~(Figure~\ref{fig:stave-workflow}). The files that the method runs and its own tests are copied unchanged. A coding agent analyzes the code and assigns each file and each span of text read by an agent to a module or to the environment, placing task-specific parts in the environment. It then writes a record for each module~(Appendix~\ref{app:modules}). Next, the coding agent builds a wrapper that launches the method through its own entry point. Every change around the copied code is recorded as a deviation with its reason. These records make the method composable~(Appendix~\ref{app:stave-compose}).

Before an ingested method is used in experiments, its behavior is checked against the source. The method's test suite is run on both the source code and the ingested copy to confirm identical outcomes. The prompts received by its agents are compared against those in the source code. Replayed runs with a scripted agent verify that both versions produce the same sequence of agent calls. A live run with a real agent completes the checks. An adapter then connects the method to the common task interface. Through it, the method receives the task, submits candidates, and reads its remaining budget, just as every other method does. When a method first runs on an environment, a bridge check evaluates a new candidate, returns its feedback, and exports the method's selection. The verified pairing is stored and reused by later runs.

The wrapping follows CLI-Anything~\citep{clianything}, in which a coding agent generates a command-line interface that calls the real backend of an application. \stave{} applies this idea to methods for automated discovery. It adds module records, equivalence checks against the source, and a unified interface for tasks and budget.

\begin{figure}[t]
\settoheight{\rowfigh}{\includegraphics[width=0.635\textwidth]{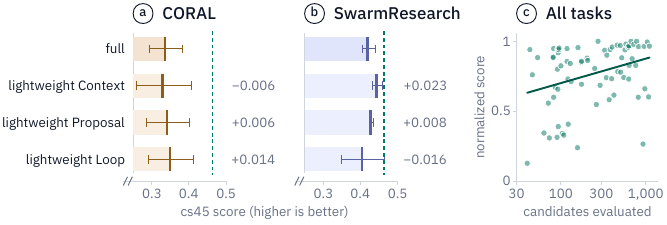}}%
\begin{minipage}[t]{0.345\textwidth}
\vspace{0pt}
\centering
{\fontsize{6.3}{\dimexpr(\rowfigh-15.3pt)/9\relax}\selectfont\setlength{\tabcolsep}{2pt}\renewcommand{\arraystretch}{1}\cellwidths{0.000}{0.000}%
\fulltab{4}{lccr}{
\toprule
Method & Native & Ingested & Diff. \\
\midrule
\multicolumn{4}{@{}l}{\emph{cs0, polyomino packing} \gloss{$\uparrow$}} \\
CORAL         & \ms{0.819}{0.003}{2} & \ms{0.792}{0.023}{2} & $-3.3\%$ \\
SwarmResearch & \ms{0.796}{0.023}{3} & \ms{0.786}{0.017}{3} & $-1.3\%$ \\
EvoX          & \ms{0.834}{0.001}{2} & \ms{0.831}{0.008}{2} & $-0.3\%$ \\
\addlinespace
\multicolumn{4}{@{}l}{\emph{cs46, job shop scheduling} \gloss{$\uparrow$}} \\
CORAL         & \ms{0.051}{0.012}{5} & \ms{0.052}{0.016}{5} & $+2.8\%$ \\
SwarmResearch & \ms{0.066}{0.012}{3} & \ms{0.066}{0.009}{3} & $+0.3\%$ \\
EvoX          & \ms{0.093}{0.003}{2} & \ms{0.095}{0.002}{2} & $+1.9\%$ \\
\bottomrule
}\par}
\captionof{table}{Ingested runs score within 3.3\% of native runs. Score, mean $\pm$ standard deviation over runs. $\uparrow$: higher is better.}
\label{tab:ingest}
\end{minipage}\hfill
\begin{minipage}[t]{0.635\textwidth}
\vspace{0pt}
\centering
\includegraphics[width=\linewidth]{module-ablation.pdf}
\captionof{figure}{(a,~b)~Replacing one module of CORAL or SwarmResearch with its lightweight version changes the mean score on cs45 by at most 0.023. Dashed: \mono{}. (c)~Across four methods and nine tasks, the normalized score of a run is positively associated with the number of candidates it evaluates (rank correlation $0.35$).}
\label{fig:modules}
\end{minipage}
\end{figure}

Table~\ref{tab:ingest} compares native and ingested runs of three published methods on two tasks.

\subsection{Composition}
\label{app:stave-compose}

The module records determine whether a module from one method can replace that of another. A composition is accepted when the replacement supplies every input required by the host method's code or mechanism. When an input arrives in a different format, a small adapter converts it. Any missing input that affects quality alone is recorded as a deviation. A runtime check confirms that the replacement module takes effect in actual model requests, and a single-module replacement preserves the host method's task instruction. At the orchestration level, an orchestration method relies solely on the protocol in Appendix~\ref{app:stave-protocol}. Because it reads views of the event log and acts through protocol operations, any orchestration method can run over any search method. This paper uses three compositions: lightweight modules in CORAL and SwarmResearch~(Section~\ref{sec:single}), Fork-and-Flush over the \mono{}~(Section~\ref{sec:existing}), and \poly{} over the \mono{}~(Section~\ref{sec:method} and Appendix~\ref{app:procedure}).

\subsection{Runtime}
\label{app:stave-runtime}

\textbf{Event log.}
Every run records a single append-only event log, where each event identifies the agent that triggered it. Large artifacts, such as candidates and evaluation feedback, are stored by content hash and referenced from the event, while action costs are attached directly to their events. Each orchestrator wake logs the view it read, and each protocol operation references its triggering wake. All run state is derived from this log, including the best candidate, the candidate currently held by each search method, and the cost incurred by each role. Workspaces and the repository of evaluated candidates are computed in the same manner, allowing them to be rebuilt at any time. A read-only audit verifies log integrity, cross-checks evaluation counts against budget records and environment server logs, and reconstructs every view from the log to confirm it matches the stored view.

\textbf{Lifecycle.}
A run can be paused, resumed, and forked, where a \emph{segment} spans from start or resume to pause or stop. Pausing or stopping interrupts every active agent, granting a brief grace period to export its best candidate. In-flight evaluations are allowed to settle, and the stop of each active assignment is recorded. Resuming continues the same run and log, reconciling any previously in-flight evaluations from environment server records before restarting interrupted assignments from where they were cut. Before resuming, the runtime verifies the run's recorded identity: the environment, each search method and its environment binding, the orchestration method, the runtime code, the model, the reasoning effort, and each method's configuration. Changes to the environment or a search method are rejected, whereas changes to other fields require explicit experimenter approval, which is logged with the segment. Forking creates a new run initialized from a prefix of an existing log, ending at a clean boundary where no assignment is running and no orchestrator wake is incomplete. The fork retains the original search methods while allowing a different orchestration method or configuration, starting with a fresh budget alongside a record of the inherited prefix cost.

\textbf{Budget.}
A run can be bounded by tokens, monetary cost, wall-clock time, or evaluations. Model call costs are computed from token counts and model pricing, evaluations are counted per instance on the environment server, and tokens are tracked per call and attributed to the calling agent and role (such as worker or orchestrator). Calls that terminate without reporting usage, such as when interrupted by a stop, are estimated conservatively: partially reported calls are billed for one additional response at maximum size, while unreported calls are billed at the size of the largest completed call for that role. Once enough calls have completed, this estimate is capped by the call duration multiplied by twice the fastest token rate observed for completed calls of that role. Calls refused before generating a response incur no charge. Estimated usage counts toward the budget identically to reported usage and is itemized separately in reports. An evaluation budget terminates a run cleanly without interruption: the environment server refuses further evaluations, and each search method exits according to its own stopping criterion. A token limit can end a run in two ways. A hard limit immediately interrupts all agents once crossed, prompting each search method to export its best candidate. A soft limit prevents any new assignment or wake from starting once reached while allowing in-flight assignments to finish, leaving the log at a valid fork point. Assignment-level token budgets are checked upon receiving a full evaluation response, which marks the end of a proposal across all methods, ensuring an assignment exceeds its token budget by at most one proposal.

\textbf{Isolation.}
Isolation in \stave{} combines private directories, standardized instructions, and post-segment audits. Each agent receives a private temporary directory for every assignment or wake. Every assignment appends the same instruction across all methods, directing the agent to work strictly within the run's files and read nothing from other runs or shared temporary directories, while orchestrators receive this instruction after their prompt. At the end of each segment, an audit inspects all recorded agent commands and flags any access outside the run directory along with the offending command and supporting evidence. This audit is purely observational and does not alter run outcomes or scores. Each segment also concludes by verifying a digest of the evaluator files against the initial digest recorded at run creation and reporting any leftover processes. Finally, evaluations execute on dedicated processor cores isolated from agent processes.

\section{Procedure of \poly{}}
\label{app:procedure}

A run of \poly{} proceeds in five steps.
\begin{enumerate}
\item \textbf{Directions.} The top orchestrator reads the task and assigns each group a distinct direction. Each group orchestrator then reads its group's direction and assigns each of its agent tracks a distinct direction.
\item \textbf{Rounds.} Every agent track executes rounds of its worker in its own isolated workspace. The worker sees only its track's assigned direction and its own prior candidates.
\item \textbf{Migration.} At predefined points, each agent track receives the best candidate from every other track in its group, or the best candidate from every other group. When within-group and cross-group migration points coincide, the track receives both sets of migrants in a single migration.
\item \textbf{Decision.} An agent track may receive multiple migrants during a single migration. Its orchestrator ignores, combines, or adopts each migrant, applying any adoptions first and combining at most one. When combining, the higher-scoring candidate between the migrant and the track's current best candidate becomes the starting candidate, while the worker reads the other as a reference.
\item \textbf{End.} The run ends when the budget is exhausted or when every agent track completes its set number of rounds. The final output is the highest-scoring candidate across all agent tracks.
\end{enumerate}
In \stave{}, \poly{} operate as an orchestration method over the \mono{}. Each agent track's direction is passed as the instruction in every assignment, and any migrant that the track adopts or combines reaches its worker through the starting candidate and the instruction of its next assignment.

\section{Tasks}
\label{app:tasks}

Table~\ref{tab:tasks} lists the nine tasks of our experiments. A candidate is a program, and the evaluator runs it on every instance of the task. Every method starts from the initial candidate of the task.

\begin{table*}[!htb]
\centering
\small
\begin{tabular}{@{}L{0.07\textwidth}L{0.24\textwidth}L{0.47\textwidth}L{0.14\textwidth}@{}}
\toprule
Task & Source & What a candidate optimizes & Score \\
\midrule
cs0 & FrontierCS, problem 0 & Pack polyominoes, with rotations and reflections, into a rectangle of smallest area & Density $\uparrow$ \\
cs45 & FrontierCS, problem 45 & Partition a graph into balanced parts with a small edge cut and communication volume & Points$/100$ $\uparrow$ \\
cs46 & FrontierCS, problem 46 & Order the operations on each machine of a job shop to minimize the makespan & Points$/100$ $\uparrow$ \\
cs167 & FrontierCS, problem 167 & Enclose many target points and few other points in a polygon with axis-parallel edges & Points$/100$ $\uparrow$ \\
\addlinespace
martin & FrontierOR, \mbox{\citet{martiniradi2024}} & Assign berth positions, berthing times and sailing speeds to ships that call at several ports & Gap and speed $\uparrow$ \\
wang & FrontierOR, \mbox{\citet{wang2019freight}} & Route commodities and assign vehicles of several types to the arcs of a freight network & Gap and speed $\uparrow$ \\
wu & FrontierOR, \mbox{\citet{wu2018lotsizing}} & Plan setups, production and inventory of several items on machines of limited capacity & Gap and speed $\uparrow$ \\
roberti & FrontierOR, \mbox{\citet{roberti2015fct}} & Ship all supplies to all demands, minimizing the sum of unit and fixed route costs & Gap and speed $\uparrow$ \\
\addlinespace
Kernel & \citet{anthropickernel} & Build a kernel for a simulated processor that computes the reference output in as few cycles as possible & Cycles $\downarrow$ \\
\bottomrule
\end{tabular}
\caption{The nine tasks of our experiments, with the source of each, what a candidate optimizes and how it is scored. Arrows give the direction of a better score. The text below defines each score.}
\label{tab:tasks}
\end{table*}

\subsection{FrontierCS}
\label{app:tasks-fcs}

FrontierCS~\citep{frontiercs} is a benchmark of open-ended problems in computer science. We use four of its algorithmic problems (\url{https://github.com/FrontierCS/Frontier-CS}), where problem $n$ is stored in \texttt{algorithmic/problems/$n$} and referred to as cs$n$. Each candidate is a C++17 program that reads one test case and outputs a solution. The benchmark's checker scores each test case, and the task score is the mean across all test cases: 70 on cs0, 15 on cs45 and cs46, and 150 on cs167. On cs0, a case's score is its packing density, computed as the number of cells divided by the area of the rectangle. These 70 cases are the official instances in Figure~\ref{fig:teaser}b. On cs45, cs46, and cs167, the checker awards 60 points at a reference value stored with the case. Below this reference, points fall linearly, while above it, each improvement of the objective by a factor of $e$ adds one point, up to 100. A case's score is its points divided by 100. Problem cs167 comes from AtCoder Heuristic Contest~039.

\subsection{FrontierOR}
\label{app:tasks-for}

FrontierOR~\citep{frontieror} collects optimization problems from published operations research papers. Its code is at \url{https://github.com/Minw913/FrontierOR}, and its data are at \url{https://huggingface.co/datasets/frontieror/FrontierOR}. Each task is named after the paper it comes from. martin is the multi-port continuous berth allocation problem of~\mbox{\citet{martiniradi2024}}. wang is the service network design problem of~\mbox{\citet{wang2019freight}}, with a heterogeneous fleet. wu is the capacitated multi-item lot sizing problem with nonidentical machines of~\mbox{\citet{wu2018lotsizing}}. roberti is the fixed charge transportation problem of~\mbox{\citet{roberti2015fct}}.

Each task has five large instances. For each instance, the benchmark provides a reference solution from a one-hour run of the Gurobi solver. A candidate is a Python program with NumPy as its only package. It runs on one processor core with 2~GiB of memory, for at most 40 seconds per instance. The benchmark excludes LP and MIP solvers. A program that imports a solver package is therefore not run, and every instance scores zero. An instance scores 1 minus the relative objective gap to the reference, floored at 0. A solution within 1\% of the reference also earns a speed term of up to 1. This term grows as the program finishes faster than the reference run. An infeasible solution scores 0. The score of the task is the mean over the five instances. Each instance evaluation runs on a processor core of its own. An evaluation that shared its core with another process is discarded and run again.

\subsection{Kernel Task}
\label{app:tasks-kernel}

The kernel task is Anthropic's original performance take-home~\citep{anthropickernel}, \url{https://github.com/anthropics/original_performance_takehome}. A candidate is a Python program that builds a kernel for a simulated VLIW SIMD processor. The kernel takes a batch of 256 inputs through a perfect binary tree of height 10 in 16 passes. At each step, it hashes the value of an input with the value of its current node. Multicore execution is disabled. The evaluator runs the kernel eight times on fresh random inputs to check its output. It then runs the kernel once more and counts its cycles. A correct kernel scores this count, and lower is better. The starting kernel takes 147{,}734 cycles. A kernel that fails a check scores 295{,}468 cycles, twice the starting count.

\section{Settings}
\label{app:settings}

We use two models from the same family, \luna{} and \sol{}, through the Codex harness. On cs0 (polyomino packing), Claude Sonnet~5.5 runs through the Claude Code harness. The other scores in Figure~\ref{fig:teaser}b are the latest results in the FrontierCS repository\footnote{\url{https://github.com/FrontierCS/Frontier-CS}}. All methods within an experiment share the same model and token budget, with a 24-hour cap per run. No agent has internet access. Every agent uses high reasoning effort.

\subsection{\poly{}}
\label{app:settings-poly}

The top and group orchestrators assign directions once, at the start of a run. In the main setting, \poly{} run nine agent tracks in three groups. Migration takes place within each group at every tenth of the token budget and across groups at a quarter, a half, and three quarters of it. The ablations in Figures~\ref{fig:diversity}b and~\ref{fig:diversity}c use this main setting. In Sections~\ref{sec:analysis-dd} and~\ref{sec:analysis-sc}, four agent tracks run in two groups, and migration follows the rounds of each agent track: within a group after every fourth round and across groups after every eighth, starting from round 25 or omitted altogether. In Figures~\ref{fig:width-depth}a and~\ref{fig:width-depth}b, 1, 4, 9, or 16 agent tracks run in groups of 1, 2, 3, or 4, and migration follows the same round schedule from the start.

Figure~\ref{fig:width-depth}c uses runs without migration with 1 and 4 agent tracks on the eight FrontierCS and FrontierOR tasks. Section~\ref{sec:width-depth} resamples agent tracks from such runs with 1, 4 and 16 agent tracks on martin, cs46, cs0 and cs45.

\subsection{Published Methods}
\label{app:settings-baselines}

CORAL, SwarmResearch, and EvoX run from their authors' code. The task evaluator scores every method.

\textbf{CORAL.}
In the module ablation, CORAL~\citep{coral} runs one agent. In the main results and Section~\ref{sec:existing}, it runs with one agent and with three agents sharing a single workspace. One three-agent run on cs167 crashed early and was rerun.

\textbf{SwarmResearch.}
SwarmResearch~\citep{swarmresearch} runs as published, with its orchestrator setting the number of agents.

\textbf{EvoX.}
EvoX~\citep{evox} runs with its default settings and a raised iteration limit, and on the kernel task its runs reach the 24-hour cap after about 10M to 12M tokens.

\textbf{Fork-and-Flush.}
In Section~\ref{sec:existing} and the main results, Fork-and-Flush runs over the \mono{}, following the schedule and settings of~\citet{forkflush}.

\textbf{\mono{}.}
The \mono{} runs until its token budget is spent.

\subsection{Evaluation}
\label{app:settings-eval}
On FrontierCS, the score of a run is the highest score achieved by any candidate within the budget across all test cases. On the kernel task, it is the cycle count of the best candidate within the budget. Table~\ref{tab:kernel} also reports intermediate results at lower token budgets, read from the same runs: 100M, 200M, and 500M with \sol{}, and 100M and 200M with \luna{}. On FrontierOR, each candidate program runs until its time limit, so its score varies across evaluations. After the search, the best candidate of each run is therefore evaluated five times~(Appendix~\ref{app:tasks-for}), and the score of the run is their mean. Before this evaluation, a static check confirms that the program imports no solver package. On cs0 (polyomino packing), the score is the mean density of the best candidate over the 70 official instances.

\section{Directive Divergence: Generation and Analysis}
\label{app:directions}

\textbf{Direction generation.}
Both the top and group orchestrators generate directions in a single tool-free model call averaging about 14k tokens. All of them receive the task statement, and group orchestrators also receive their assigned group direction, while none have access to any evaluated candidates or scores. Each direction specifies a representation, a construction method, and an improvement strategy. For example, a direction on martin begins: ``Build a complete schedule on berth bands, then use simulated annealing to change band assignments, visit order within bands, and sailing speeds.'' Similarly, one on the kernel task begins: ``Express each cached level as a multilinear polynomial of Boolean path bits over 32-bit arithmetic, compute its coefficients from the runtime tree, and evaluate with multiply\_add and shared intermediates.''

\textbf{Example direction hierarchies.}
Below we summarize the direction titles from three runs, each configured with four agent tracks across two groups. On martin (berth scheduling), one group follows route-first construction, split into space-time decomposition and feasible schedule search, and the other follows conflict-focused search, split into conflict-focused repair and route trajectory search. On cs0 (polyomino packing), the groups follow shelf packing (bottom-left contour and stochastic grid search) and free rectangle packing (shelf packing and grid relocation). On the kernel task, they follow gather pipeline scheduling (dependency-driven software pipeline and hybrid scalar-vector execution) and cached level-specialized traversal (shallow-level selection tables and path-coded subtree lookahead).

\begin{figure*}[!htb]
\centering
\includegraphics[width=\textwidth]{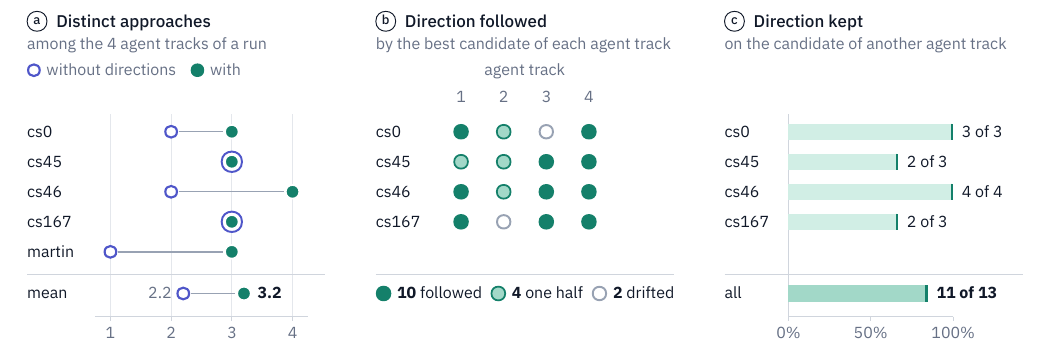}
\caption{Effects of directions. (a)~Distinct approaches among four agent tracks, without and with directions. (b)~Whether each agent track's best candidate follows its direction. (c)~Agent tracks that keep working along their own direction after moving onto the candidate of another agent track.}
\label{fig:directions}
\end{figure*}

\textbf{Approach labels.}
Using Claude Code (Claude Opus~5.5, high reasoning effort), we read the best candidate of each agent track per task, group candidates with the same algorithmic structure into approaches~(Figure~\ref{fig:directions}a), and judge whether each follows its assigned direction in full, in part, or takes another approach~(Figure~\ref{fig:directions}b). For Figure~\ref{fig:directions}c, we evaluate each agent track in a separate session: Claude is given the code changes the track makes after moving onto another candidate, along with the run's four directions in shuffled order without track labels, and identifies which direction those changes follow.

\begin{figure*}[!htb]
\centering
\includegraphics[width=\textwidth]{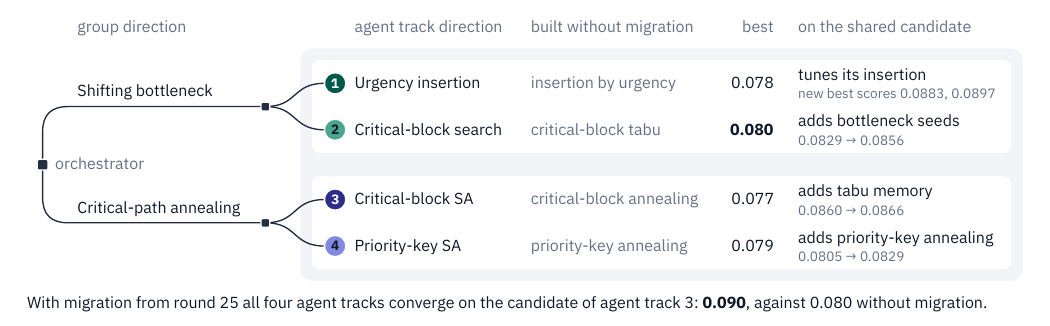}
\caption{The hierarchy of directions of one run on cs46. Each row gives the direction of an agent track, what the agent track built without migration with its best score, and what it added to the shared candidate after migration from round 25.}
\label{fig:direction-tree}
\end{figure*}

\textbf{Effects of assigned directions.}
Figure~\ref{fig:directions} summarizes the three measurements from Sections~\ref{sec:analysis-dd} and~\ref{sec:analysis-sc}. With assigned directions, the four agent tracks cover more distinct approaches on three of the five tasks~(Figure~\ref{fig:directions}a). Most agent tracks implement their assigned direction~(Figure~\ref{fig:directions}b), and most that build on another agent track's candidate continue working along their own direction~(Figure~\ref{fig:directions}c). Figure~\ref{fig:direction-tree} illustrates the full direction hierarchy for a run on cs46. Without migration, the four agent tracks build four candidates, and the best of them scores 0.080. With migration from round 25, all four agent tracks move onto the candidate of agent track~3. Agent track~2 then adds initial seeds using the shifting-bottleneck construction from its group's direction. Agent track~4 adds annealing over priority keys from its own direction, agent track~3 adds a tabu memory to its annealing on critical blocks, and agent track~1 tunes its urgency insertion. The final candidate scores 0.090.

\textbf{Scaling to nine tracks.}
The same pattern appears with nine agent tracks on roberti. The agent track whose direction is to destroy and repair shipment plans builds the leading candidate. The agent track for cycle-space search adds alternating-cycle moves to that candidate. Each later improvement matches the direction of the agent track that adds it.

\section{Selective Convergence: Measurements and Case Studies}
\label{app:migration}

\begin{figure*}[!htb]
\centering
\includegraphics[width=\textwidth]{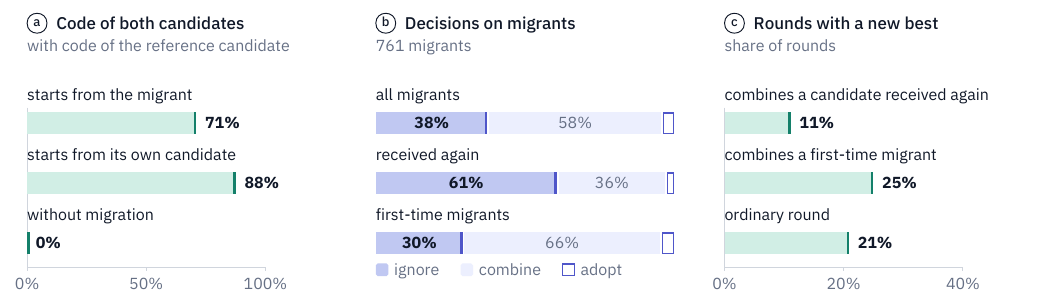}
\caption{What combining carries and what ignoring filters out. (a)~Candidates of combination rounds that contain code unique to the reference candidate. (b)~Decisions of the receiving orchestrators on migrants. (c)~Rounds that produce a new best candidate.}
\label{fig:combination}
\end{figure*}

\begin{figure*}[!htb]
\centering
\includegraphics[width=\textwidth]{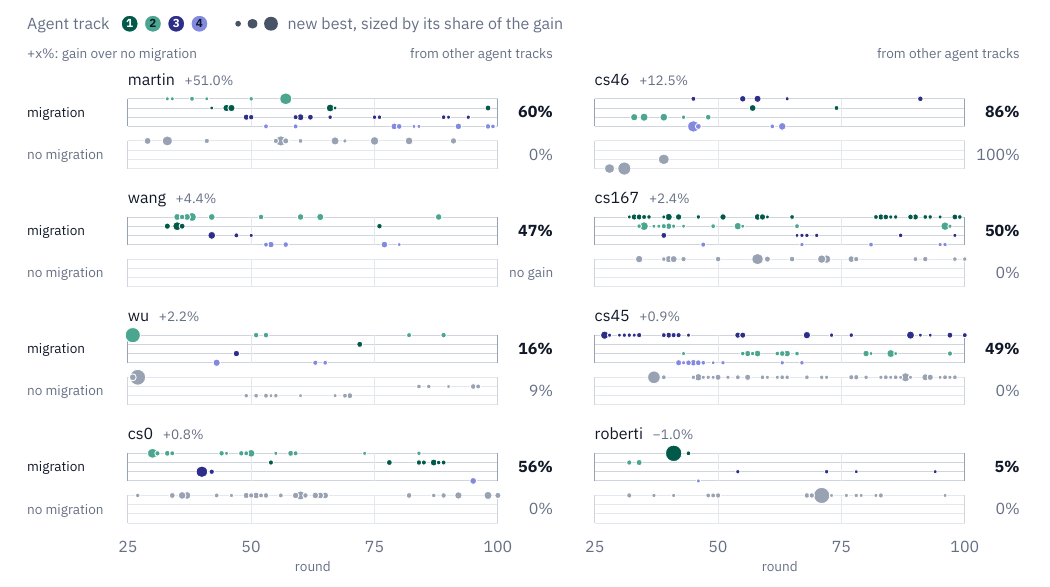}
\caption{New best scores after round 25, per task. Each line is an agent track, and each dot a new best of the run, sized by its share of the later gain. Color: with migration from round 25. Gray: without migration.}
\label{fig:contributors}
\end{figure*}

\textbf{Migration measurements.}
Figures~\ref{fig:combination} and~\ref{fig:contributors} give the measurements of Section~\ref{sec:analysis-sc}. A candidate produced in a combination round contains code unique to the reference candidate when at least three of its lines appear in the reference candidate and not in the starting candidate. Comments, imports and lines under 16 characters are not counted. An adoption selects a higher-scoring candidate in 27 of 28 cases. In Figure~\ref{fig:contributors}, the share of a new best is its gain over the previous best of the run, divided by the total gain after round 25.

\textbf{Rule-based combination ablation.}
Because the combination accounts for most orchestrator decisions in \poly{}, this variant removes the receiving orchestrator and retains the combination step under a simple score-based rule. We use two runs per task (four runs on martin) under the same setup and budget as Table~\ref{tab:main}. Whenever the top migrant scores higher than a track's best candidate, the worker runs a combination round with a generic instruction and ignores other migrants. It combines on roughly a third of migrant decisions (compared with 43\% for receiving orchestrators in the same setting) and trails \poly{} by 3\% on average across all eight tasks, achieving comparable scores on martin and cs167 while dropping by 6.3\% on cs46 and 11.5\% on wu. The improvement over the score-only ablation suggests that the combination itself is beneficial, while the remaining gap to \poly{} suggests that the receiving orchestrators provide additional value beyond a simple combination rule.

\FloatBarrier
\textbf{Case studies of orchestrator decisions.}
We trace three decisions through the run records. On cs167, the agent tracks follow four directions: greedy rectangle growth (agent track~1), adaptive tile search (agent track~2), a dynamic program over slab intervals (agent track~3), and profile annealing (agent track~4). On martin and cs46, the directions are those in Appendix~\ref{app:directions} and Figure~\ref{fig:direction-tree}.

\emph{Ignore: a candidate the agent track already built on} (cs46, migration from round 25). After round 82, agent track~3, whose own best is 0.0883, combines with the best candidate of agent track~4 (0.0896) and reaches 0.0889. At each of its next four migrations, it receives the same candidate again. Its orchestrator ignores this migrant each time, noting that the best candidate of the agent track ``already includes the offer's heap decoder and isolated priority-search RNG''. The code agrees: every line from the migrant's latest change is already present in agent track~3's candidate. At round 91, agent track~3 improves its own candidate to 0.0900, the best score of the run. Without migration, the run ends at 0.0801.

\emph{Ignore, then combine: a higher score with nothing new behind it} (martin, migration from round 25). After round 54, agent track~3, whose own best is 0.5964, receives the best candidate of agent track~4 (0.6003). Its orchestrator ignores it, noting that the migrant ``adds no new search mechanism: it only extends the existing route LNS cutoff''. The code agrees: the migrant differs from the candidate of agent track~3 in a single line, a time limit. Agent track~3 continues its repair of visits and reaches 0.6104 at round 57. One migration later, it combines with the new best candidate of agent track~2 (0.7478) and adds its repair. It reaches 0.7519 at round 59, 0.8228 at round 66, and 0.8938 at the end, each setting a new best score for the run.

\emph{Adopt: continue from the leader's candidate} (cs167, migration from round 25). After round 29, agent track~2, whose own best is 0.5063, receives the best candidate of agent track~1. This candidate scores 0.5728, which was the best score in the run at that point. The orchestrator of agent track~2 adopts it. Agent track~2 continues from it and reaches 0.5729 at round 33. After one combination with the next version of agent track~1, it reaches 0.5792 at round 35, setting a new best score for the run six rounds after the adoption. Agent tracks~1 and~2 then trade the lead, and agent track~2 produces the final best candidate at 0.5930.

\end{document}